\documentclass{article}
\usepackage{iclr2026_conference,times}

\usepackage{amsmath,amsfonts,bm}

\def\eqref#1{equation~\ref{#1}}

\def\1{\bm{1}}

\DeclareMathAlphabet{\mathsfit}{\encodingdefault}{\sfdefault}{m}{sl}
\SetMathAlphabet{\mathsfit}{bold}{\encodingdefault}{\sfdefault}{bx}{n}

\newcommand{\data}{\text{data}}
 
\newcommand{\iid}{\overset{\text{i.i.d.}}{\sim}} 
\newcommand{\defeq}{\vcentcolon=}

\newcommand{\cmark}{\textcolor{green}{\ding{51}}}
\newcommand{\xmark}{\textcolor{red}{\ding{55}}}

\newcommand{\real}{\mathbb{R}}
\newcommand{\dgamma}[2]{\mathcal{D}_{\gamma}(#1\,\Vert\,#2)}
\newcommand{\hgamma}[1]{\mathcal{H}_{\gamma}(#1)}
\newcommand{\cgamma}[2]{\mathcal{C}_{\gamma}(#1, #2)}
\newcommand{\norm}[1]{\left\lVert#1\right\rVert}
\newcommand{\expect}[2]{\mathbb{E}_{#1}\left[#2\right]}
\newcommand{\eexpect}[3]{\mathbb{E}_{#1}\mathbb{E}_{#2}\left[#3\right]}

\newcommand{\dkl}[2]{\mathcal{D}_{\text{KL}}(#1\,\Vert\,#2)}
\newcommand{\deter}[1]{\left\lvert#1\right\rvert}
\DeclareMathOperator{\supp}{supp}

\newcommand{\Lcal}{\mathcal{L}}

\newcommand{\Pcal}{\mathcal{P}}

\DeclareMathOperator*{\argmin}{arg\,min}

\usepackage[utf8]{inputenc}
\usepackage[T1]{fontenc}
\usepackage{hyperref}
\usepackage{url}
\usepackage{booktabs}
\usepackage{amsfonts}
\usepackage{nicefrac}
\usepackage{microtype}
\usepackage{multirow}
\usepackage{xcolor}
\usepackage{hyperref}
\usepackage{natbib}
\usepackage{algorithmic,algorithm}

\usepackage{adjustbox}
\usepackage{amsmath}
\usepackage{amssymb}
\usepackage{mathtools}
\usepackage{amsthm}
\usepackage{pifont}
\usepackage{xcolor}
\usepackage{bm}
\usepackage{tikz}
\usetikzlibrary{positioning, arrows.meta, calc}
\usepackage{wrapfig}
\usepackage{subcaption}  
\usepackage{caption}
\usepackage[capitalize,noabbrev]{cleveref}
\usepackage{makecell}

\newtheorem{theorem}{Theorem}[section]
\newtheorem{proposition}[theorem]{Proposition}

\usepackage{tocloft}
\title{Pareto Variational Autoencoder}

\author{Mincheol Cho\textsuperscript{1}$^*$\quad Yedarm Seong\textsuperscript{2}$^*$\quad Joong-Ho Won\textsuperscript{1,2}\\
    \textsuperscript{1}Department of Statistics, Seoul National University\\
    \textsuperscript{2}Interdisciplinary Program in Artificial
Intelligence, Seoul National University\\
\texttt{\{code1478,mybirth0407,won.j\}@snu.ac.kr}}

\iclrfinalcopy
\begin{document}

\maketitle
\def\thefootnote{*}\footnotetext{Equal contribution.}\def\thefootnote{\arabic{footnote}}

\begin{abstract}
This paper
introduces a new class of multivariate power-law distributions---the symmetric Pareto (symPareto) distribution---which can be viewed as an $\ell_1$-norm-based counterpart of the multivariate $t$ distribution,
with the motivation of capturing the heavy tail of the target distribution in generative modeling and bringing robustness to noise in downstream tasks such as image denoising. 
The symPareto distribution possesses many attractive information-geometric properties with respect to the $\gamma$-power divergence that 
is a natural alternative to the Kullback-Leibler divergence, the core of the conventional variational autoencoder (VAE) models, for power families.
Leveraging the joint minimization view of variational inference, this paper proposes the ParetoVAE, a probabilistic autoencoder that minimizes the $\gamma$-power divergence between two statistical manifolds.
ParetoVAE employs the symPareto distribution for both prior and encoder, with flexible decoder options including multivariate $t$ and symPareto distributions. 
Empirical evidence demonstrates the effectiveness of ParetoVAE across multiple domains through varying the types of the decoder. 
The $t$ decoder achieves superior performance in sparse, heavy-tailed data reconstruction and word frequency analysis; the symPareto decoder enables robust high-dimensional denoising.

\end{abstract}
\section{Introduction}
For over a decade since its introduction, the Variational Autoencoder \citep[VAE,][]{kingma2013auto} has stood the test of time as a fundamental probabilistic generative model for scalable probabilistic inference and representation learning.
Conventional VAEs typically employ exponential-family distributions, most notably multivariate Gaussian, for their probabilistic model due to their mathematical tractability. 
However, the exponential tail assumption often falls short when modeling real-world data that exhibit heavy tails and extreme events.
For example,
scale-free network degree distributions  \citep{Baraba_si_1999} and long-tailed class-frequency distributions 
\citep{Zhang2023Longtail}
challenge models built on light-tail assumptions. 
In particular, the VAE literature has pointed out that Gaussian-based VAEs tend to underestimate tail probabilities, over-regularize latent codes, and fail to capture rare but informative events \citep{lafon2023vaeapproachsamplemultivariate,kim2024tvariational}.

To address these limitations, recent work \citep{takahashi2018student,abiri2020variationalautoencodersstudentstprior,kim2024tvariational} has explored VAEs based on the multivariate Student's $t$ distribution, yet the latter constitutes only one option among many heavy-tailed distribution families. In particular, classical extreme-value theory suggests that univariate Pareto distribution-based modeling is well suited to capturing tail and extreme behavior \citep{balkema1974residual, Pickands1975}. Motivated by this, we introduce a new multivariate generalization of the Pareto family—the symmetric Pareto (\textbf{symPareto}) distribution— and corresponding heavy-tail VAE framework, named \textbf{ParetoVAE}. ParetoVAE incorporates symPareto distributions as key components, overcoming the representational limitations of Gaussian VAEs in extreme-value scenarios %
and
inducing sparsity in the latent embedding space %
through the inherent $\ell_1$ formulation. %

The use of symPareto distributions in conventional VAEs raises computational challenges, especially for the evidence lower bound (ELBO) estimation.
Specifically, the Kullback-Leibler (KL) divergence between two symPareto distributions lacks a closed-form expression, necessitating numerical integration that becomes computationally prohibitive as the dimension grows, or Monte Carlo methods that cost extra variability.
We address this issue by adopting an information-geometric joint minimization framework based on the $\gamma$-power divergence, serving as a tractable alternative to the KL divergence. This reformulation admits closed-form expressions between power-law distributions, thereby enabling efficient optimization for modeling heavy-tailedness.

This work naturally extends the family of heavy-tailed  variants of VAEs from Student’s $t$ distributions to symPareto. In particular, we generalize the $t^3$VAE \citep{kim2024tvariational} structure into a symPareto-based formulation. 
\Cref{table:heavyVAE_variants} provides an overview of the resulting latent/decoder distribution combinations and their corresponding reconstruction loss/regularization structures (either $\ell_1$ or $\ell^2_2$).
It shows how our proposal broadens the 
$t$-based heavy-tailed VAE family to a symPareto-based class.  Notably, incorporating symPareto distributions induces an $\ell_1$ term in the objective, 
featuring sparsity and robustness in heavy-tailed VAE models.
\begin{table}[!t]
\centering
\caption{Comparison of heavy-tailed VAE variants. Each tuple denotes (latent regularization, reconstruction loss), where the components are either $\ell_1$ or squared $\ell_2$ ($\ell_2^2$).}
\begin{tabular}{lcc}
\toprule
\multirow{2}{*}{\makecell[l]{Latent distribution\\(Encoder / Prior)}}
& \multicolumn{2}{c}{Decoder distribution (Generator)} \\
\cmidrule(lr){2-3}
& Student's $t$ & \textbf{SymPareto} \\
\midrule
Student's $t$ & ($\ell_2^2$, $\ell_2^2$) \citep{kim2024tvariational}
& ($\ell^2_2$, $\ell_1$) \\
\textbf{SymPareto} & ($\ell_1$, $\ell_2^2$)
& ($\ell_1$, $\ell_1$) \\
\bottomrule
\end{tabular}
\label{table:heavyVAE_variants}
\end{table}
\vspace{-2mm}

\paragraph{Related Work} Recognizing the limitations of Gaussian distributions in standard VAEs, many researchers have proposed approaches that modify the ELBO by altering the prior, encoder, or decoder.
On the prior side, spike-and-slab priors \citep{tonolini20aspikeandslab}, Dirichlet priors \citep{joo2020dirichlet}, and tilted-Gaussian variants \citep{floto2023the} have been explored as non-Gaussian alternatives.
A distinct line of work incorporates heavy-tailed distributions directly into the VAE components. Student’s $t$ decoders improve robust density estimation \citep{takahashi2018student}; heavy-tailed radii and conditional angles target multivariate extremes \citep{lafon2023vaeapproachsamplemultivariate}; conditional $t$-based decoders enhance class-conditional generation quality \citep{bouayed2025conditionalt3vae}; and spherical Cauchy encoders combined with a uniform prior effectively capture directional structure \citep{sablica2025SphericalCauchy}.

Besides modifying the model  distributions, other VAE approaches focus on replacing the divergence measure itself. For example, Rényi's $\alpha$-divergence \citep{li2016renyi}, skew-geometric Jensen-Shannon divergence \citep{deasy2021alphavaes}, and $\beta$-divergence \citep{AKRAMI2022107886} have been used in VAEs for specific purposes such as robust estimation. Beyond alternative divergences, some approaches directly reformulate the ELBO as a joint minimization problem, such as InfoVAE \citep{zhao2018infovae} with mutual-information regularization and Coupled VAE \citep{hao2023coupledvariationalautoencoder} with entropic optimal transport. Notably, the $t^3$VAE \citep{kim2024tvariational} introduces a joint minimization framework that leverages the $\gamma$-power divergence and replaces the prior, encoder, and decoder distributions with multivariate $t$ distributions, based on information geometric principles \citep{amari2016information, eguchi2021pythagoras}.

Other generative models, especially those based on the generative adversarial network (GAN) framework, have also been developed to explicitly capture heavy-tail behaviors by changing the prior distribution or divergence. Some GAN-based models use power-law priors, such as univariate $t$ \citep{Feder2020} and Pareto \citep{huster21a} distributions. Others  apply some exotic divergences, such as the Lipschitz-regularized $\alpha$-divergence \citep{chen2024robust}. Furthermore, normalizing flows \citep{laszkiewicz2022marginal, hickling2024} and diffusion models \citep{pandey2024heavytaileddiffusionmodels, Lian2025Cauchydiff} have garnered attention for their ability to handle rare or extreme data points by moving beyond the Gaussianity assumption.

\section{Theoretical Background}
\subsection{Variational Autoencoder (VAE)}  

VAE aims to approximate the true data distribution $p_{\text{data}}(x)$ by modeling the marginal likelihood as $p_\theta(x) = \int p_\theta(x|z)p_Z(z) \, dz$,  where $z$ represents a latent variable. Due to the intractability of directly computing the posterior $p_\theta(z|x)$, VAE employs variational inference to approximate this distribution. The VAE framework consists of two primary components, encoder (inference model) $q_\phi(z|x) \in \mathcal{F}$ and decoder (generative model) $p_\theta(x|z) \in \mathcal{G}$, where $\mathcal{F}$ and $\mathcal{G}$ are  spaces of density functions parameterized by deep neural networks. The encoder approximates the posterior $p_\theta(z|x)$, while the decoder generates a sample $x$ conditioned on the latent variable $z$. 

The primary objective is to minimize the KL divergence $\dkl{\cdot}{\cdot}$ between the true posterior $p_\theta(z|x)$ and its approximation $q_\phi(z|x)$ (encoder). This is equivalent to maximizing the evidence lower bound (ELBO) of the marginal log-likelihood, expressed as
\begin{align*}
    &\text{ELBO}_{\theta, \phi}(x)
    = \mathbb{E}_{z \sim q_\phi(\cdot|x)}[\log p_\theta(x|z)] - \dkl{q_\phi(z|x)}{p_Z(z)}.
\end{align*}
Here $p_Z(z)$ refers to the prior density, which is commonly assumed to be a standard $m$-variate Gaussian $p_Z(z)\sim \mathcal{N}_m(0,I)$. Typically, both the encoder and decoder are also chosen as multivariate Gaussian
\begin{equation*}\label{VAEdistribution}
    q_\phi(z|x) \sim \mathcal{N}_m(\mu_\phi(x), \Sigma_\phi(x)), \quad
    p_\theta(x|z) \sim \mathcal{N}_n(\mu_\theta(z), \sigma^2 I).
\end{equation*}
with diagonal encoder variance $\Sigma_\phi(x)=\text{diag} (\sigma_\phi^2(x))$ to simplify  computation. As a result of the Gaussianity assumption, the objective function of the VAE can be written as the sum of the mean squared error (MSE,  $\expect{z\sim q_{\phi}(\cdot|x)}{\frac{1}{2\sigma^2}\norm{x-\mu_\theta(z)}^2}$) and a KL regularization term.
\paragraph{VAE as a Joint Minimization Problem}  
The VAE objective can be viewed as a joint minimization problem between two statistical manifolds \citep{han2020projections}. The model distribution manifold $\mathcal{M}_{\text{model}}$ and  the data distribution manifold $\mathcal{M}_{\text{data}}$ are defined as 
\begin{equation*}
    \mathcal{M}_{\text{model}} = \{p_\theta(x, z) = p_\theta(x|z)p_Z(z) : \theta \in \Theta\}, \ \mathcal{M}_{\text{data}} = \{q_\phi(x, z) = p_{\text{data}}(x)q_\phi(z|x) : \phi \in \Phi\}.
\end{equation*}
The KL divergence between these manifolds can be expressed as follows:
\begin{equation*}\label{jointdkl}
    \dkl{q_\phi}{p_\theta} = -\mathbb{E}_{x \sim p_{\text{data}}}[\text{ELBO}_{\theta, \phi}(x)] - \mathcal{H}(p_{\text{data}}),
\end{equation*}  
where $\mathcal{H}(p_{\text{data}})$ is the differential entropy of the data distribution. Therefore, maximizing the ELBO can be reformulated as the following joint minimization problem:
\begin{equation}\label{jointklproblem}
    (p_{\theta^*}, q_{\phi^*}) =  \text{argmin}_{p \in \mathcal{M}_{\text{model}}, q \in \mathcal{M}_{\text{data}}} \dkl{q}{p}.
\end{equation}  
This perspective allows us to interpret VAE as minimizing the KL divergence between $\mathcal{M}_{\text{model}}$ and $\mathcal{M}_{\text{data}}$, which can be solved by the information-geometric $em$-algorithm \citep{csiszar1984information, han2020projections}. The key point is that, when constructing VAE structures, one can \emph{bypass an explicit ELBO maximization} and instead directly solve a joint minimization problem. Moreover, this view naturally motivates replacing KL divergence with alternative divergences to move beyond Gaussianity.

\subsection{Distributions in Power-law Families}
A random variable $X$ follows a (univariate) power-law distribution if its probability density or mass function $p(x)$ is proportional to $x^{-\alpha}$, $\alpha > 0$ \citep{Newman_2005}. We introduce some multivariate extensions of power-law distributions relevant to heavy-tailed VAE models.

\paragraph{Multivariate $t$ distribution}
The $n$-variate Student's $t$ distribution with degrees of freedom $\nu>0$ has its density function as
\begin{equation}\label{eqn:mvt}
t_n(x|\mu,\sigma^2 I_n,\nu) =  \frac{T_{n,\nu}}{\bar{\sigma}} \left( 1 + \frac{1}{\nu} \norm{\frac{x-\mu}{\sigma}}^2_2  \right)^{-\frac{\nu+n}{2}}, \quad T_{n,\nu} =\frac{\Gamma(\frac{\nu+n}{2})}{(\nu\pi)^{\frac{n}{2}}\Gamma(\frac{\nu}{2})}.
\end{equation}
where $\bar{\sigma} := \prod_{i=1}^n \sigma_i$. Here $\mu \in \mathbb{R}^n$ and $\sigma \in \mathbb{R}^n_{+}$ denote the location and scale parameters, respectively, and the division $(x-\mu)/\sigma$ is to be understood element-wise, with a slight abuse of notation. It is widely regarded as a heavy-tailed generalization of the multivariate Gaussian, since it converges to $\mathcal{N}_n(\mu,\sigma^2 I_n)$ as $\nu \to \infty$.
\paragraph{Multivariate Symmetric Pareto distribution} Although several formulations of the multivariate Pareto distribution have been proposed \citep{Arnold1993,Hanagal1996,rootzen2017}, most lack explicit density representations suitable for the computation of divergence and are restricted to positive supports. Motivated by Mardia’s multivariate Pareto of the first kind \citep{Mardia1962}, we introduce the multivariate symmetric Pareto distribution (symPareto). Its density is defined as
\begin{equation}\label{eqn:sympar}
\mathcal{P}_n(x \mid \mu, \sigma, \nu) =  \frac{C_{n,\nu,\nu}}{\bar{\sigma}}
  \left( 1+ \frac{1}{\nu}\norm{\frac{x - \mu}{\sigma}}_1 \right)^{-(\nu+n)}, \quad C_{n,\nu_1,\nu_2} = \frac{\Gamma(\nu_1+n)}{(2\nu_2)^n\Gamma(\nu_1)}. 
\end{equation}
This distribution can be regarded as a heavy-tailed analogue of the product of univariate Laplace distributions, or as an $\ell_1$-norm–based counterpart of the multivariate $t$ distribution. 
Further properties of the symPareto distribution are provided in Appendix \ref{appendixA}.
\begin{figure}[!t]
    \centering
    \begin{subfigure}[4cm]{0.59\textwidth}
        \centering
    \includegraphics[width=\linewidth]{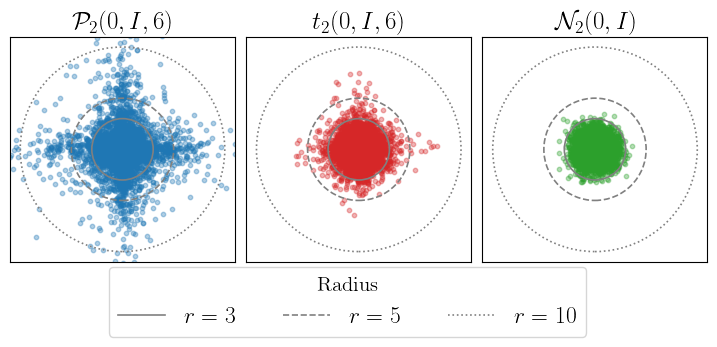}
        \caption{}
        \label{fig:densities_a}
    \end{subfigure}
    \hfill
    \begin{subfigure}[4cm]{0.39\textwidth}
        \centering
    
\includegraphics[width=\linewidth]{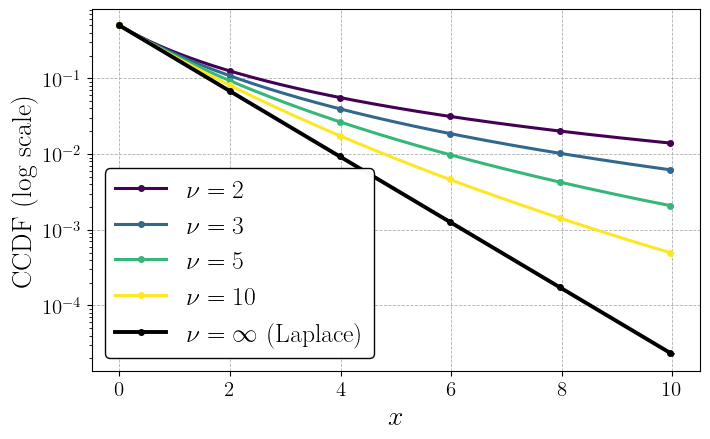}
        \caption{}
        \label{fig:densities_b}
    \end{subfigure}
    \caption{(a) 2D scatter plots of SymPareto (left), Student's $t$ (middle), and Gaussian (right). 
    (b) Log-scale CCDF comparison of SymPareto with varying $\nu$.}
\label{fig:densities}
\end{figure}

\Cref{fig:densities} illustrates characteristic behaviors of the proposed symPareto distribution. \Cref{fig:densities_a} displays scatter plots of 5,000 samples drawn from the symPareto, Student’s $t$, and Gaussian distributions in two dimensions. Most Gaussian samples concentrate within radius $r \leq 3$ due to the exponentially decaying tail, whereas Student’s $t$ produces noticeably more samples beyond this range. The symPareto distribution exhibits even heavier tails, with many extreme samples lying outside radius 5 or 10. Moreover, the samples of symPareto tend to align with the coordinates, producing a cross-like shape. This reflects the $\ell_1$-norm structure in its density.

\Cref{fig:densities_b} shows the complementary cumulative distribution functions (CCDFs) of the symPareto distribution on a log scale for various values of $\nu$. For small $\nu$, the CCDF exhibits polynomial decay, indicating heavy tails. As $\nu$ increases, the tail becomes lighter, and in the limit $\nu \to \infty$ the symPareto converges to the Laplace distribution, which decays exponentially.

\subsection{Information Geometry and \texorpdfstring{$\gamma$}{gamma}-power Divergence}

In this section, we briefly introduce the $\gamma$-power divergence as an alternative to the KL divergence from an information-geometric perspective. More formal and detailed exposition of these concepts can be found in \citet{amari2016information}.
\paragraph{Divergence in information geometry}
In information geometry, a family of probability distributions is regarded as a statistical manifold $\mathcal{S}$, and a specific distribution in the family is a point on $\mathcal{S}$. To quantify the discrepancy between two points on $\mathcal{S}$, one typically employs a differentiable function  $\mathcal{D}: \mathcal{S}\times\mathcal{S} \to [0,\infty)$,  called a divergence.
A divergence not only measures separation of points but also induces geometric structures on $\mathcal{S}$, including an affine connection $\nabla$ that governs how tangent vectors are transported between nearby points. The connection $\nabla$ in turn defines $\nabla$-geodesics, i.e., one-dimensional submanifolds %
that generalize the notion of straight lines on the statistical manifold.

Formally, each $\nabla$-geodesic can be expressed linearly with respect to affine coordinate systems associated with $\nabla$. In this sense, the manifold $\mathcal{S}$ is said to be \emph{$\nabla$-flat}. This property enables powerful tools of geometric analysis, such as joint minimization algorithms \citep{csiszar1984information, han2020projections}.
\paragraph{KL divergence} A well-known example of a divergence is the KL divergence. One of the corresponding geodesics is the $e$-geodesic ($e$ for exponential), defined by 
\begin{align*} l_e(x) \propto \exp ((1-t)\log p(x) + t \log q(x) ),\quad t \in [0,1]. 
\end{align*}
In particular, $e$-geodesics characterize distributions in the exponential families, implying that these families form $e$-flat submanifolds. Thus, the KL divergence naturally induces geometric structure with respect to  exponential families. However, not all statistical manifolds exhibit such family. For instance, for distributions in the power-law family, such as the $t$ and generalized Pareto distributions, the KL divergence does not induce a dually flat geometric structure. 

\paragraph{$\gamma$-power divergence} A divergence  suitable for the power-law families is the $\gamma$-power divergence \citep{kim2024tvariational}, a generalization of the notion due to \citet{eguchi2021pythagoras}. %
It is defined as
\begin{equation*}\label{dgammadef}
\dgamma{q}{p}\defeq\gamma^{-1}\cgamma{q}{p}-\gamma^{-1}\hgamma{q}, \quad \gamma \in (-1, \infty) \setminus \{0\}
\end{equation*}
\begin{equation*}
\hgamma{p}\defeq -\norm{p}_{1+\gamma} = -\left( \int p(x)^{1+\gamma}dx \right)^{\frac{1}{1+\gamma}}, \quad \cgamma{q}{p}\defeq -\int q(x) \bigg(\frac{p(x)}{\norm{p}_{1+\gamma}}\bigg)^\gamma dx.
\end{equation*}
where $\hgamma\cdot$ and $\cgamma{\cdot}{\cdot}$ are called the $\gamma$-power entropy and $\gamma$-power cross-entropy, respectively.
This divergence parallels the $e$-geodesic for the KL divergence by introducing the $\gamma$-power geodesic,  which induces $\gamma$-flat submanifolds as
\begin{equation}\label{gammaflat}
\mathcal{S}_\gamma = \left\{ p_\theta(x) \propto (1 + \gamma \theta^\top s(x))^{\frac{1}{\gamma}} : \theta \in \Theta \right\},
\end{equation}
where $s(x)$ is the sufficient statistic of the given distribution.
When the symPareto has $\mu=0$, $s(x) = |x| \in \real^n$ is a valid sufficient statistic. In this case, the symPareto density  can be expressed in the $\gamma$-flat form (\ref{gammaflat}) with $\gamma = -\frac{1}{\nu+n}$. 
\paragraph{Upper bound of $\gamma$-power divergence for flatness}
However, when $\mu \neq 0$, the symPareto distribution no longer admits a sufficient statistic $s(x)$ of the required form
even though the $\gamma$-power divergence between two symPareto distributions with different $\mu$ can be written in closed form.
Consequently,
$\gamma$-flatness 
is not preserved
in the noncentral symPareto distributions.
\begin{figure}[!t]
    \centering
\includegraphics[width=0.7\linewidth]{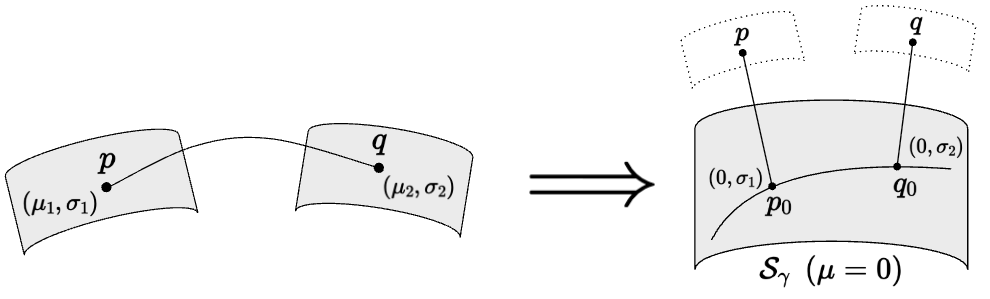}
    \caption{Illustration of two symPareto manifolds with different $\mu$ and their translation to the $\gamma$-flat manifold $S_\gamma$ for analyzing the $\gamma$-power divergence.}
\label{fig:translation_for_flat}
\end{figure}

To handle this case, we consider a translation of the distributions. By shifting the location parameters $\mu_1,\mu_2$ to the origin, the corresponding zero-centered distributions $p_0=\Pcal_n(0,\sigma_1,\nu)$ and $q_0=\Pcal_n(0,\sigma_2,\nu)$ lie on the $\gamma$-flat manifold $S_\gamma$ with $\gamma = -\frac{1}{\nu+n}$.   
\Cref{fig:translation_for_flat} illustrates two manifolds of the symPareto distribution with different $\mu$, and their translation to the $\gamma$-flat manifold $S_\gamma$. We then obtain an upper bound of $\dgamma{p}{q}$ by $\gamma$-power divergence between $p_0$ and $q_0$ together with an additional term reflecting the translation cost in terms of the $\ell_1$-distance between $\mu_1$ and $\mu_2$ relative to the scale.
\begin{theorem}[Upper bound for $\gamma$-power divergence between two noncentral symPareto distributions]\label{thm:gammapower_upperbound}
Let $n \geq 1$, $\nu > 1$, and $\gamma = -\frac{1}{\nu+n}$. 
For $p_0 = \mathcal{P}_n(0, \sigma_1,\nu)$ and $q_0 = \mathcal{P}_n(0,\sigma_2,\nu)$,
the $\gamma$-power divergence between $p_0$ and $q_0$ is finite when $\nu >1$ and can be expressed in closed-form
\begin{align}\label{eq:Paretodgamma_mu0}
    \dgamma{p_0}{q_0}  =
    C' \left[ \bar{\sigma}_2^{-\frac{\gamma}{1+\gamma}} \left( 1 + \frac{1}{\nu-1}\norm{\frac{\sigma_{1}}{\sigma_{2}}}_{1}\right) -\bar{\sigma}_1^{-\frac{\gamma}{1+\gamma}}\left(\frac{\nu + n -1}{\nu -1}\right)\right],
\end{align}
where $C' := C'(n,\nu,\gamma) = (\nu+n)C_{n,\nu-1,\nu}^{\frac{\gamma}{1+\gamma}}$.
Furthermore, for two noncentral symPareto distributions $p = \Pcal_n(\mu_1,\sigma_1,\nu)$ and $q = \Pcal_n(\mu_2,\sigma_2,\nu)$, 
the divergence $\dgamma{p}{q}$ has an upper bound
\begin{align} \label{eq:dgamma_ub}
   \dgamma{p}{q}
    &\leq \dgamma{p_0}{q_0}
    + 
    \beta
    \norm{\frac{\mu_{1}-\mu_{2}}{\sigma_{2}}}_1,
\end{align}
with $\beta = \left(1+\frac{n}{\nu}\right)C^{\frac{\gamma}{1+\gamma}}_{n,\nu-1,\nu}\bar{\sigma}_2^{-\frac{\gamma}{1+\gamma}}$. In (\ref{eq:dgamma_ub}), equality holds when $\mu_1 = \mu_2$.
\end{theorem}
\section{The Pareto Variational Autoencoder}\label{PaVAE}
\subsection{The ParetoVAE Structure}\label{sec31}
In this section, we introduce the ParetoVAE framework and compute the corresponding $\gamma$-loss objective via the $\gamma$-power divergence. All detailed derivations and proofs are in \Cref{appendixB}.
\paragraph{Prior, decoder, and encoder}
Motivated by (\ref{jointklproblem}), we set a minimization problem for VAE as minimizing the $\gamma$-power divergence between two joint manifolds: 
\begin{equation}\label{eq:jointgammaproblem}
(q_{\phi^*},\ p_{\theta^*})=\text{argmin}_{\theta\in \Theta,\; \phi\in \Phi} \dgamma{q_{\phi}}{p_{\theta}},
\end{equation}
where $q_{\phi}(x,z)= q_\phi(z|x)p_{\text{data}}(x)$ and $p_{\theta}(x,z) = p_{\theta}(x|z)p(z)$. Under this problem setup, the construction of ParetoVAE starts from the heavy-tailed joint decoder model:
\begin{equation}\label{eq:joint_decoder}
    p_{\theta}(x,z) \propto
   \left[
        1  + \frac{1}{\nu} \left( \norm{z}_1 +
            \frac{\norm{x - \mu_\theta(z)}^2_2}{\sigma^2}
        \right)
    \right]^{-\frac{2(\nu +m)+n}{2}}.
\end{equation}
From (\ref{eq:joint_decoder}), we 
deduce
the prior $p(z)$ and %
decoder $p_\theta(x \mid z)$:
\begin{align*}
    p(z) &=\mathcal{P}_m(z \mid 0, \mathbf{1}_m, \nu), 
    \quad
    p_{\theta}(x \mid z) =t_n\left(x\mid \mu_\theta(z), \ \frac{\nu + \norm{z}_1}{2(\nu+m)}\sigma^2 I_n, \ 2(\nu+m) \right)
\end{align*}
For the encoder, we also adopt a symPareto distribution consistent with the prior, while increasing the degree of freedom by $n/2$ to reflect the contribution of the data dimension:
\begin{align*}
    q_\phi(z|x) &=\mathcal{P}_m(z \mid \mu_\phi(x), \sigma_\phi(x),\nu + n/2).
\end{align*}
\paragraph{Reparameterization Trick for symPareto}
To enable gradient-based learning, the VAE framework employs the reparameterization trick \citep{kingma2013auto}. 
Exactly as Student's $t$-distribution can be represented in terms of Gaussian and chi-squared variables, symPareto admits a representation of a Laplace-Gamma mixture, allowing easy reparameterization.
\begin{proposition}\label[proposition]{prop:repara_Pareto}
Let $Z\sim \mathcal{L}_n(0,I_n)$ and $W\sim\mathrm{Gamma}(\nu,1)$ be independent, where $\mathcal{L}_n(0,I_n)$ has i.i.d.\ univariate Laplace $\mathcal{L}_1(0,1)$ components.
Then $T:=(\nu/W)Z$ satisfies $T\sim\mathcal{P}_n(0,\mathbf{1}_n,\nu)$.
\end{proposition}
\subsection{Derivation of the $\gamma$-loss} The computation of $\dgamma{q_{\phi}}{p_{\theta}}$ with $\gamma = -\frac{2}{2\nu+2m+n}$ results in a closed-form expression.
By simplifying the constants and utilizing the \emph{alternative} prior expression (cf. \citet{kim2024tvariational}), we obtain the $\gamma$-loss function for the ParetoVAE under the mild condition  $(m+1)\gamma + 1 \neq 0$:
\begin{equation}\label{eq:altnerative_gammaloss}
\mathcal{L}^{\text{alt}}_\gamma(\theta, \phi) =  \mathbb{E}_{x \sim p_{\data}} \biggl[  
            \frac{1}{2\sigma^2} 
            \mathbb{E}_{z \sim q_{\phi}(\cdot|x)}
            \norm{x - \mu_\theta(z)}_2^2 + \alpha \dgamma{q_\phi}{p_{\text{alt}}} \biggr],
\end{equation}
where $p_{\text{alt}} =  \mathcal{P}_m(0, k \mathbf{1}_m, \nu+n/2)$, 
$k = \frac{\nu}{\nu+n/2} \left( \sigma^{-n} (2/\pi)^{-\frac n2} C_{n/2,\nu-1,\nu}\right)^{\frac{1}{\nu+ n/2-1}}$, 
and
$\alpha = -\frac{\gamma \nu}{2C_2}$ with
$$
C_2 = \left\{  C_{m,\nu,\nu} T_{n,2\nu+2m} \sigma^{-n}  \left(2 + \frac{2m}{\nu}\right)^{\frac {n}{2}}\left(\frac{\nu-1}{\nu+m+n/2-1}\right)\right\}^{\frac{\gamma}{1+\gamma}}
.
$$
In other words, the $\gamma$-loss can be understood as a sum of the mean squared error (MSE) and the $\gamma$-power divergence regularizer between the encoder and the \textit{alternative} prior, $p_{\text{alt}}$.

Moreover, to incorporate $\gamma$-flatness into the optimization process, we apply the result of \Cref{thm:gammapower_upperbound} to the regularizer:
\begin{equation}\label{eq:gamma_loss_upperbound}
\mathcal{L}^{\text{alt}}_\gamma(\theta, \phi) \le   
\mathbb{E}_{x \sim p_{\data}} \biggl[  
    \frac{1}{2\sigma^2} 
    \mathbb{E}_{z \sim q_{\phi}(\cdot|x)}
    \norm{x - \mu_\theta(z)}_2^2 
    + \alpha \dgamma{q_{\phi,0}}{p_{\text{alt}}}
    + \alpha \beta\norm{\mu_\phi(x)}_1
\biggr] =: \mathcal{L}_\gamma(\theta, \phi),
\end{equation}
where $\beta$ is the value in \Cref{thm:gammapower_upperbound} and $q_{\phi,0} =\mathcal{P}_m(z \mid 0, \sigma_\phi(x),\nu + n/2)$. Our practical objective $\mathcal{L}_\gamma(\theta, \phi)$ thus consists of three parts: the $\ell_2^2$-reconstruction loss, the $\gamma$-power divergence under $\gamma$-flatness, and an $\ell_1$ penalty term on $\mu_\phi(x)$.
\paragraph{Limiting behavior} %
We theoretically analyze the limiting behavior of $\alpha$, $k$, and $\beta$ %
in (\ref{eq:altnerative_gammaloss}) as $\nu\to\infty$. 
    \begin{proposition}[Limiting behavior of the $\gamma$-loss]\label[proposition]{prop:limit_of_consts}
For fixed $n$, $m$ and $x$, and $\gamma = -\frac{2}{2\nu+2m+n}$,
$$
\lim_{\nu \to \infty } \alpha = \frac 12, \quad \lim_{\nu \to \infty } k = \lim_{\nu \to \infty } \beta= 1, \quad \lim_{\nu \to \infty } \dgamma{q_\phi}{p_{\text{alt}}} = \dkl{q_{\phi,\infty}}{p_{\text{alt},\infty}},
$$
where $q_{\phi,\infty} = \mathcal{L}_m(\mu_\phi(x),\sigma_\phi(x))$ and $p_{\text{alt},\infty} = \mathcal{L}_m(0,\mathbf{1}_m)$ are limiting distributions of $q_\phi$ and $p_{\text{alt}}$.
\end{proposition} \Cref{prop:limit_of_consts} shows that as $\nu \to \infty$, the $\gamma$-loss converges to the LaplaceVAE (LVAE) objective with the regularizer weight $\frac{1}{2}$; LVAE is a VAE with Laplace prior and encoder distributions together with a Gaussian decoder  \citep{Geadah2024LVAE}. In this sense, ParetoVAE can be regarded as a heavy-tailed extension of the LVAE. 

Moreover, in practice, the weight $\alpha$ and corresponding $\beta$ (coupled with $\alpha$) in (\ref{eq:gamma_loss_upperbound}) can be fine-tuned in the same spirit as the $\beta$-VAE  \citep{higgins2017betavae}. Under such tuning, the modified $\gamma$-loss smoothly converges to that of $\beta$-LVAE in the $\nu \to \infty$ limit.

\subsection{Decoder Selection: SymPareto Decoder with $\ell_1$ Reconstruction Error}
We may also modify the joint decoder distribution by replacing the $\ell_2^2$ reconstruction error term $\norm{x -\mu_\theta(z)}_2^2$ in (\ref{eq:joint_decoder}) with an $\ell_1$-norm-based variant:
\begin{equation}\label{eq:joint_decoder_pareto}
    p_{\theta}(x,z) \propto
   \left[
        1  + \frac{1}{\nu} \left( \norm{z}_1 +
            \frac{\norm{x - \mu_\theta(z)}_1}{\sigma}
        \right)
    \right]^{-(\nu +m+n)}.
\end{equation}
This leads to the $\gamma$-loss function %
in which the MSE is replaced by the mean absolute error (MAE) when
$\gamma = -\frac{1}{\nu+m+n}$:
\begin{equation}
\mathcal{L}_\gamma(\theta, \phi) =  \mathbb{E}_{x \sim p_{\data}} \biggl[  
            \frac{1}{\sigma} 
            \mathbb{E}_{z \sim q_\phi(\cdot|x)}
            \norm{x - \mu_\theta(z)}_1 + 2\alpha D_{\gamma}(q_{\phi,0} \,\Vert\, p_{\text{alt}}) + 2\alpha\beta \norm{\mu_\phi(x)}_1\biggr],   
\label{eq:gamma_loss_l1decoder}
\end{equation}
where $q_{\phi,0} =  \mathcal{P}_m(0, \sigma_\phi(x) ,\nu+n),$ $p_{\text{alt}} =  \mathcal{P}_m(0, k \mathbf{1}_m,\nu+n)$, and
$$k=\frac{\nu}{\nu+n}\left(C_{n,\nu-1,\nu}
   \sigma^{-n}\right)^{\frac{1}{\nu+n-1}}, \quad   \alpha = -\frac{\gamma\nu}{2C_2}, \quad C_2= \left(C_{n+m,\nu,\nu}\frac{\nu-1}{\nu+n+m-1}\sigma^{-n}\right)^{\frac{\gamma}{1+\gamma}}.$$
Thanks to the %
MAE in the
loss function, the model promotes robustness to extreme values.  In the same way, we can apply a symPareto decoder to $t^3$VAE, thereby obtaining an %
MAE-based
$t^3$VAE variant; see \Cref{appendixB:t3vae_symPareto_dec}.

\section{Experiments}
In this section, we evaluate ParetoVAE on both low and high-dimensional datasets under different decoder choices. We provide a comprehensive comparison against VAEs with different distributions: Gaussian VAE (VAE), LaplaceVAE (LVAE), and $t^3$VAE. Experimental details are given in \Cref{appendixC}. We additionally report a wall-clock comparison of $\gamma$-loss training versus ELBO-based training; see \Cref{appendixC:Computational_Cost}. Throughout, the hyperparameter $\nu$ is held fixed for $t^3$VAE and ParetoVAE (without tuning); see \Cref{appendixD} for related discussion.

\subsection{Sparse Heavy-tailed Data Analysis with $t$-decoder}
We evaluated ParetoVAE with a $t$-decoder on two representative tasks: low-dimensional graph degree distributions and high-dimensional word token vectors. As a point of comparison for tail modeling, we also include a deterministic autoencoder (AE) baseline. %
We employed the two-sample MMD test \citep{gretton2012kernel} %
to test the hypothesis \begin{equation}\label{eq:MMDtest}
H_0:\; p_{\text{data}} = p_{\text{recon}} 
\quad \text{vs.}\quad 
H_1:\; p_{\text{data}} \ne p_{\text{recon}}
\end{equation}
and report the resulting $p$-values,
where $p_{\text{recon}}$ is the distribution of the reconstructed samples.

\paragraph{Graph degree reconstruction} 
We constructed a joint in- and out-degree count distribution of a directed graph 
using the SNAP Epinions social network \citep{Richardson2003epinion}. 
In addition to the MMD test, we also measured the sliced 1-Wasserstein distance (SWD; \citealp{Bonneel2014SWD}) in both head and tail regions, defined as the top 10\% of samples according to their $\ell_2$ norm.

\begin{figure}[!t]
  \centering
  \begin{minipage}[t]{0.48\textwidth}\vspace{0pt}\centering
    \subcaptionbox{2d hexbin of joint in/out-degree counts \label{fig:graph-hexbin}}{%
    \includegraphics[width=0.88\linewidth]{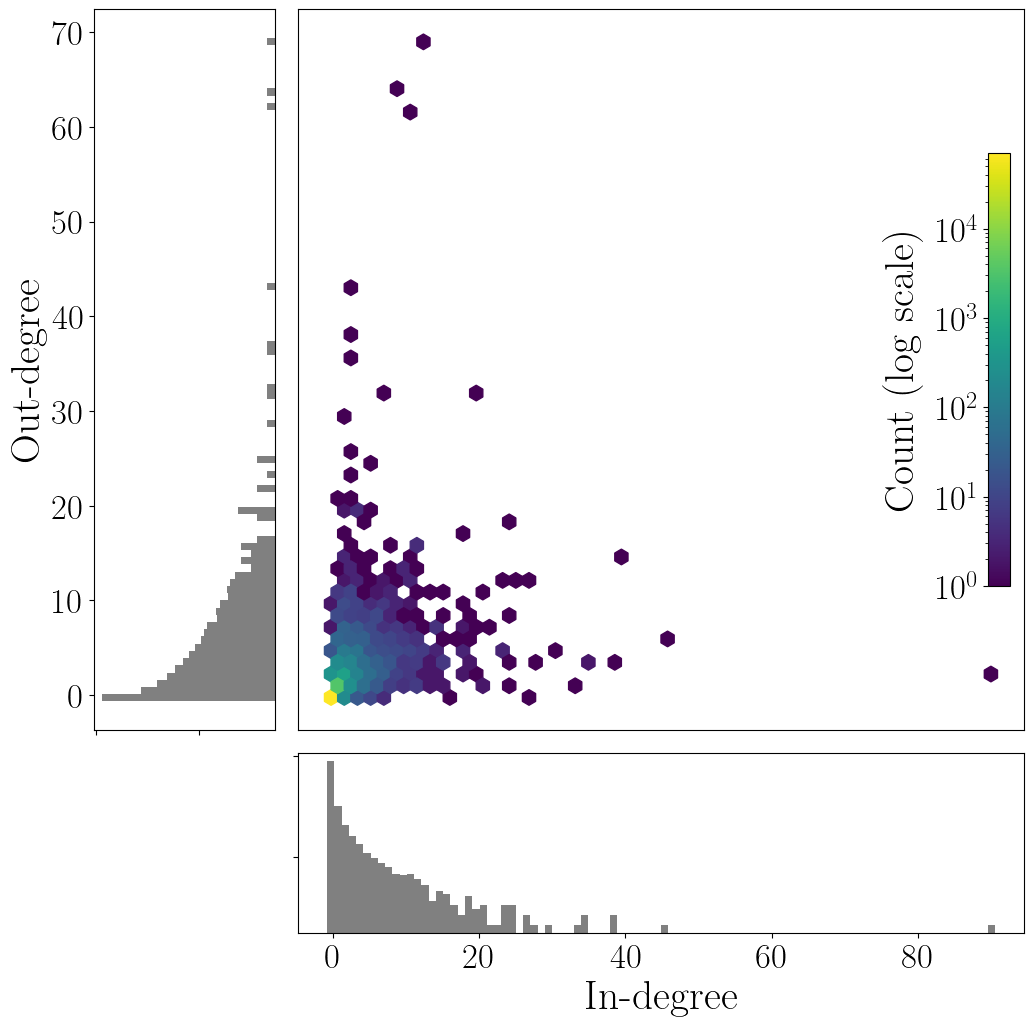}
    }
  \end{minipage}\hfill
  \begin{minipage}[t]{0.50\textwidth}\vspace{0pt}\centering
    \subcaptionbox{SWD convergence curve on tail (log-scale)\label{fig:tail_swd}}
    {%
\includegraphics[width=\linewidth]{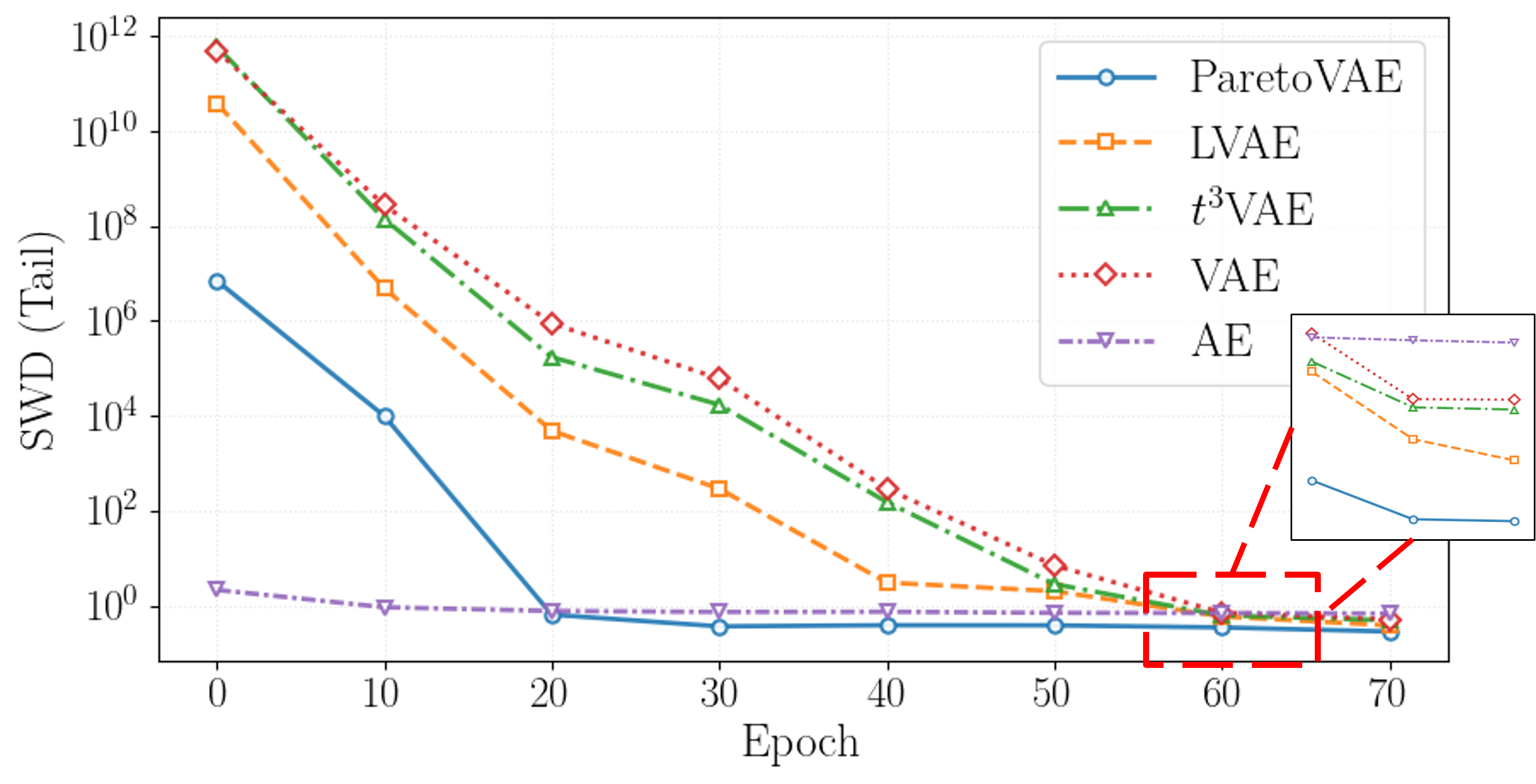}
    }
    
    \vspace{7pt} 
    
    \subcaptionbox{Overall SWD, tail SWD, and tail MMD $p$-values (mean $\pm$ standard deviation over 10 runs). Overall $p$-values are omitted since all models fail to reject.\label{table:tail_metrics}}{%
      \begin{adjustbox}{width=0.9\linewidth}
        \begin{tabular}{lccc}
          \toprule
          Model & SWD (Overall) ($\downarrow$)  & SWD (Tail)  ($\downarrow$)& $p$-value (Tail)\\
          \midrule
          ParetoVAE & $\mathbf{0.044 \pm 0.005}$ & $\mathbf{0.170 \pm 0.029}$ & $0.221 \pm 0.144$ \cmark \\
          LVAE      & $0.055 \pm 0.009$          & $0.301 \pm 0.084$          & $0.119 \pm 0.090$ \cmark \\
          $t^3$VAE  & $0.055 \pm 0.005$          & $0.389 \pm 0.040$          & $0.181 \pm 0.110$ \cmark \\
          VAE       & $0.061 \pm 0.018$          & $0.402 \pm 0.025$          & $0.042 \pm 0.030$ \xmark \\
          AE    &   $0.074 \pm 0.030$         &       $0.621 \pm 0.304 $   & $0.028 \pm 0.027 $ \xmark \\
          \bottomrule
        \end{tabular}
      \end{adjustbox}
    }
  \end{minipage}
  \caption{Consolidated results for graph-degree reconstruction on the Epinions network.}
  \label{fig:combo_tail}
\end{figure}

\Cref{fig:graph-hexbin} shows a hexagonal binned scatterplot (hexbin) of the joint degree counts, revealing a sparse, power–law shape. \Cref{fig:tail_swd} presents SWD convergence curves during training. We observe that the models with $\ell_1$-regularization (ParetoVAE, LVAE) converge more rapidly than those with $\ell_2^2$-regularization (VAE, $t^3$VAE), indicating enhanced robustness to extreme values. %
\Cref{table:tail_metrics}  summarizes SWD metrics and tail MMD $p$-values. In all metrics, ParetoVAE achieved the lowest SWDs in both parts, showing its ability to capture tails and sparse extremes. By contrast, VAE and AE often rejected $H_0$, indicating poor tail fits.

\paragraph{Word frequency analysis} Based on the WikiText-2 dataset \citep{merity2017pointer}, we constructed 19,962-dimensional %
bag-of-words
representations from all tokens occurring at least 5 times. For head-tail analysis, the \emph{head} was defined as the set of the 2,241 most frequent words, and the \emph{tail} as the set of the 2{,}241 least frequent words among those with frequency $\ge 5$.  For each part, we report the overlap ratio between the sets induced by reconstructions and the ground truth and  the Jaccard similarity %
between the two sets. 

As summarized in \Cref{table:wikitext2_wordfreq}, ParetoVAE achieved the highest overlap and Jaccard scores for both head and tail. 
It also attains non-negligible MMD $p$-values on both parts, whereas baselines typically rejected $H_0$ in at least one part, indicating that ParetoVAE better captures the power-law structure. In contrast, AE captured neither tail nor head, and the others were only  good at reconstructing head.

\begin{table}[!t]
\centering
\caption{Metrics for word frequency reconstruction on WikiText-2. Reported values are the mean $\pm$ standard deviation over three runs. \cmark\ denotes cases where the $p$-value does not reject the null hypothesis at conventional significance levels (0.05 or 0.01), whereas \xmark\ indicates rejection.}
\label{table:wikitext2_wordfreq}
\begin{minipage}{\linewidth}  
\centering
\setlength{\tabcolsep}{3pt}
\renewcommand{\arraystretch}{1.15}
\begin{adjustbox}{width=0.95\linewidth}
\begin{tabular}{lcccccc}
\toprule
\multirow{2}{*}{Model} & \multicolumn{3}{c}{Head} & \multicolumn{3}{c}{Tail} \\
\cmidrule(lr){2-4}\cmidrule(lr){5-7}
 & Overlap ($\uparrow$) & Jaccard ($\uparrow$) & $p$-value & Overlap ($\uparrow$) & Jaccard ($\uparrow$) & $p$-value \\
\midrule
ParetoVAE & $\mathbf{0.981 \pm 0.001}$ & $\mathbf{0.964 \pm 0.001}$ & $0.417 \pm 0.237$ \cmark & $\mathbf{0.717 \pm 0.035}$ & $\mathbf{0.560 \pm 0.043}$ & $0.178 \pm 0.161$ \cmark\\
LVAE  & $0.772 \pm 0.008$ & $0.629 \pm 0.010$ & $0.233 \pm 0.148$ \cmark & $0.230 \pm 0.003$ & $0.130 \pm 0.002$ & $0.001 \pm 0.000$  \xmark \\
$t^3$VAE  & $0.739 \pm 0.002$ & $0.586 \pm 0.002$ & $0.665 \pm 0.116$ \cmark & $0.226 \pm 0.001$ & $0.127 \pm 0.001$ & $0.001 \pm 0.000$  \xmark \\
VAE       & $0.775 \pm 0.017$ & $0.633 \pm 0.022$ & $0.229 \pm 0.200$ \cmark & $0.224 \pm 0.009$ & $0.126 \pm 0.006$ & $0.001 \pm 0.001$ \xmark \\
AE        & $0.642 \pm 0.007$ & $0.473 \pm 0.008$ & $0.001 \pm 0.000$  \xmark & $0.197 \pm 0.004$ & $0.109 \pm 0.003$ & $0.001 \pm 0.000$ \xmark \\
\bottomrule
\end{tabular}
\end{adjustbox}
\end{minipage}
\end{table}

\vspace{-1mm}

\subsection{Image Denoising Application with SymPareto Decoder}\label{sec:denoising}
We conducted a denoising task using ParetoVAE with a symPareto decoder on benchmark datasets encompassing MNIST \citep{deng2012mnist}, SVHN \citep{Netzer2011SVHN}, Omniglot \citep{Brenden2015Omniglot}, CIFAR10 \citep{krizhevsky2009learning}, and CelebA \citep{liu2015faceattributes}. Evaluation metrics were comprised of PSNR and SSIM to assess the quality of images reconstructed from corruption. For class-related metrics, we report: (1) \textbf{$\overline{\text{accuracy}}$}, obtained by applying linear probing directly to the latent variables sampled from the corrupted images. (2) (class) \textbf{consistency}, quantified as the agreement between the class predictions of a clean and reconstructed image using a pretrained external classifier exclusively on clean images. 

Similarly to %
\citet{Vincent2008DAE}, we corrupted the original data $x$ to obtain noisy inputs $x'$, which are passed through the VAE models to reconstruct $\hat{x}$. The main objective includes an MAE loss between $x$ and $\hat{x}$. This procedure has been shown to yield a theoretically valid objective for VAEs \citep{im2016denoisingcriterionvariationalautoencoding}, and we extend this argument to ParetoVAE in \Cref{appendixC:denoise_theory}.
\begin{table}
\centering
\caption{Quantitative results for denoising task with a noise probability of 0.5 on various datasets. Mean $\pm$ standard deviation reported for 5 runs (class-related metrics are not reported for CelebA).}
\label{table:denoising_results}
\begin{minipage}{0.8\linewidth}  
\centering
\setlength{\tabcolsep}{2pt}
\begin{adjustbox}{width=\linewidth}
\begin{tabular}{llccccc}
\toprule
\textbf{Dataset} & \textbf{Model} & \textbf{PSNR ($\uparrow$)} & \textbf{SSIM ($\uparrow$)} & $\overline{\textbf{Accuracy}}(\uparrow)$ & \textbf{Consistency ($\uparrow$)} \\
\midrule
\multirow{4}{*}{MNIST} 
& ParetoVAE & $\bold{24.185 \pm 0.074}$ & $\bold{0.950 \pm 0.001}$ & $\bold{0.909 \pm 0.005}$ & $\bold{0.983 \pm 0.001}$ \\
& LVAE     & $20.246 \pm 0.154$ & $0.891 \pm 0.025$ & $0.828 \pm 0.011$ & $0.954 \pm 0.005$ \\
& $t^3$VAE     & $22.985 \pm 0.389$ & $0.935 \pm 0.005$ & $0.799 \pm 0.019$ & $0.979 \pm 0.001$ \\
& VAE    & $18.516 \pm 0.138$ & $0.840 \pm 0.002$ & $0.741 \pm 0.004$ & $0.913 \pm 0.002$ \\
\midrule
\multirow{4}{*}{SVHN} 
& ParetoVAE & $\bold{25.980 \pm 0.630}$ & $\bold{0.878 \pm 0.010}$ & $\bold{0.215 \pm 0.005}$ & $\bold{0.782 \pm 0.021}$ \\
& LVAE     & $23.276 \pm 0.374$ & $0.786 \pm 0.018$ & $0.204 \pm 0.009$ & $0.528 \pm 0.057$ \\
& $t^3$VAE     & $23.488 \pm 1.864$ & $0.797 \pm 0.076$ & $0.198 \pm 0.003$ & $0.570 \pm 0.208$ \\
& VAE    & $21.028 \pm 0.309$ & $0.690 \pm 0.013$ & $0.197 \pm 0.002$ & $0.276 \pm 0.020$ \\
\midrule
\multirow{4}{*}{CIFAR10} 
& ParetoVAE & $\bold{20.552 \pm 0.119}$ & $\bold{0.723 \pm 0.002}$ & $\bold{0.368 \pm 0.002}$ & $\bold{0.341 \pm 0.006}$ \\
& LVAE     & $16.622 \pm 0.105$ & $0.498 \pm 0.003$ & $0.285 \pm 0.008$ & $0.181 \pm 0.005$ \\
& $t^3$VAE     & $19.584 \pm 0.064$ & $0.664 \pm 0.004$ & $0.316 \pm 0.001$ & $0.259 \pm 0.014$ \\
& VAE    & $15.726 \pm 0.068$ & $0.457 \pm 0.006$ & $0.234 \pm 0.016$ & $0.165 \pm 0.005$ \\
\midrule
\multirow{4}{*}{Omniglot} 
& ParetoVAE & $\bold{20.783 \pm 0.389}$ & $\bold{0.903 \pm 0.007}$ & $\bold{0.257 \pm 0.003}$ & $\bold{0.564 \pm 0.038 }$ \\
& LVAE     & $11.953 \pm 0.031$ & $0.716 \pm 0.001$ & $0.222 \pm 0.026$ & $0.000 \pm 0.000$ \\
& $t^3$VAE     & $11.918 \pm 0.034$ & $0.712 \pm 0.001$ & $0.032 \pm 0.005$ & $0.000 \pm 0.000$ \\
& VAE    & $11.917 \pm 0.035$ & $0.712 \pm 0.001$ & $0.033 \pm 0.002$ & $0.000 \pm 0.000$ \\
\midrule
\multirow{4}{*}{CelebA} 
& ParetoVAE & $\bold{25.125 \pm 0.065}$ & $\bold{0.818 \pm 0.002}$ & - & - \\
& LVAE & $21.487 \pm 0.027$ & $0.708\pm 0.003$ & - & - \\
& $t^3$VAE     & $22.406 \pm 0.452$ & $0.741 \pm 0.012$ & - & - \\
& VAE    & $18.554 \pm 0.017$ & $0.598 \pm 0.000$ & - & - \\
\bottomrule
\end{tabular}
\end{adjustbox}
\end{minipage}
\vspace{-4mm}
\end{table}
\begin{figure}
  \centering
  \begin{minipage}[3cm]{0.7\textwidth}
    \centering
    \begin{subfigure}{\linewidth} \includegraphics[width=\linewidth]{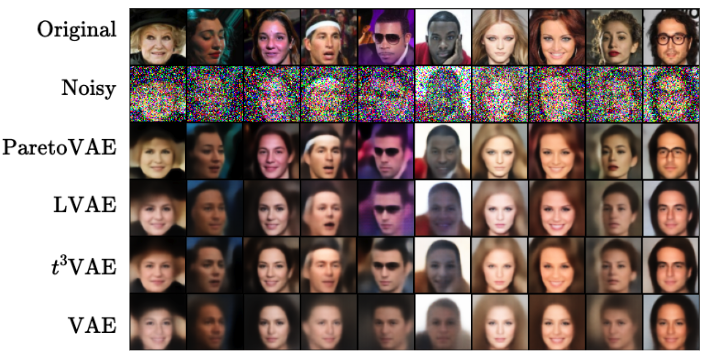}
        \caption{CelebA }
        \label{fig:celeba_noise}
    \end{subfigure}
  \end{minipage}\hfill
  \begin{minipage}[3cm]{0.29\textwidth}
    \centering
    \begin{subfigure}[t]{0.48\linewidth}
      \centering
      \includegraphics[width=\linewidth]{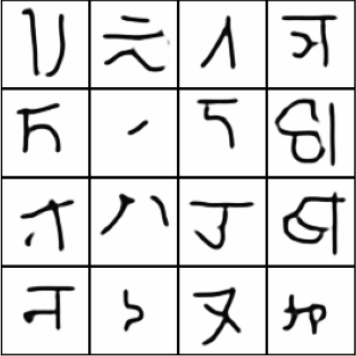}
      \caption{Original}
      \label{fig:Omniglot_origin}
    \end{subfigure}\hfill
    \begin{subfigure}[t]{0.48\linewidth}
      \centering
      \includegraphics[width=\linewidth]{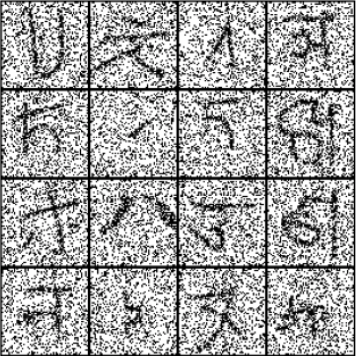}
      \caption{Noisy}
      \label{fig:Omniglot_noisy}
    \end{subfigure}
    \begin{subfigure}[t]{0.48\linewidth}
      \centering
      \vspace{2mm}
      \includegraphics[width=\linewidth]{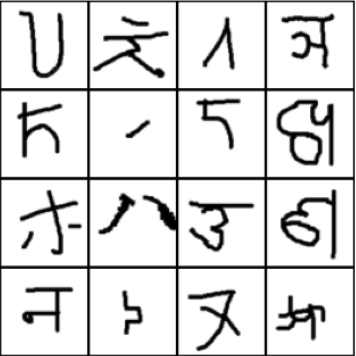}
      \caption{ParetoVAE}
      \label{fig:Omniglot_ParetoVAE}
    \end{subfigure}\hfill
    \begin{subfigure}[t]{0.48\linewidth}
      \centering
      \vspace{2mm}
      \includegraphics[width=\linewidth]{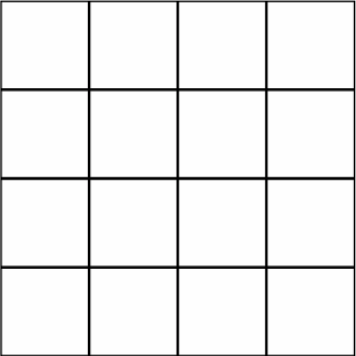}
      \caption{The others}
      \label{fig:Omniglot_Others}
    \end{subfigure}
  \end{minipage}
  \caption{Denoising results on the benchmark datasets (with noise probability of 0.5). (a) displays the results on CelebA. For Omniglot, (b) shows the original images, (c) the noisy images, and the denoised images from ParetoVAE and other VAEs are shown in (d), and (e), respectively.}
  \label{fig:denoising-figs}
  \vspace{-3mm}
\end{figure}
The results are summarized in 
\Cref{table:denoising_results}. Across all datasets, ParetoVAE consistently outperformed  baseline models. We attribute this advantage to the MAE term in the $\gamma$-loss, which improves robustness to outliers and enhances recovery of fine-grained structures. The $t^3$VAE was competitive on MNIST but its performance degraded on complex datasets like Omniglot, highlighting the advantage of ParetoVAE in high-dimensional denoising.

\Cref{fig:denoising-figs} compares denoised images from datasets corrupted with salt-and-pepper noise, applied either in RGB or grayscale. On CelebA (\Cref{fig:celeba_noise}), $t^3$VAE yielded visually sharper reconstructions than VAE, but often generated %
samples not too close to the input.
LVAE better preserved input-specific features, though with lower fidelity. ParetoVAE appears to combine both strengths, retaining distinctive features while achieving superior reconstruction quality, illustrating the benefit of the symPareto distribution.

Interestingly, on Omniglot, all models except ParetoVAE failed to reconstruct the original images from noisy inputs, even after fine-tuning hyperparameters (\Cref{fig:Omniglot_ParetoVAE} and \Cref{fig:Omniglot_Others}). This outcome may stem from the fact that Omniglot is highly sparse in terms of classes, making it difficult for light-tailed or $\ell^2_2$-based regularization schemes to capture its underlying structure.
\section{Conclusion}
We have introduced the multivariate symmetric Pareto distribution (symPareto) and proposed ParetoVAE, which employs symPareto prior and encoder with flexible decoders (Student’s $t$ or symPareto). By leveraging the information-geometric $\gamma$-power divergence and the joint minimization viewpoint to variational inference, ParetoVAE induces a tractable $\gamma$-loss as an alternative to the ELBO-based one. Empirical results show that ParetoVAE captures the power-law behavior of the data and enhances robustness to outliers. Further discussion is provided in \Cref{appendixD}.
\section*{Acknowledgements}
All authors were supported
by the AI-Bio Research Grant through Seoul National University (No. 0413-20230050), 
Institute of Information \& communications Technology Planning \& Evaluation
(IITP) grant funded by the Korea government (MSIT, No. RS-2021-II211343, Artificial Intelligence Graduate School Program (Seoul National University))
and by the National Research
Foundation of Korea (NRF) grant funded by the Korea government (MSIT, No. RS-2024-00337691).

\bibliography{references}

@inproceedings{
kim2024tvariational,
title={$t^3$-Variational Autoencoder: Learning Heavy-tailed Data with Student's t and Power Divergence},
author={Juno Kim and Jaehyuk Kwon and Mincheol Cho and Hyunjong Lee and Joong-Ho Won},
booktitle={The Twelfth International Conference on Learning Representations},
year={2024},
}

@article{Mardia1962,
author = {K. V. Mardia},
title = {{Multivariate Pareto Distributions}},
volume = {33},
journal = {The Annals of Mathematical Statistics},
number = {3},
publisher = {Institute of Mathematical Statistics},
pages = {1008 -- 1015},
year = {1962},
}

@article{Arnold1993,
title = {Multivariate distributions with generalized Pareto conditionals},
journal = {Statistics and Probability Letters},
volume = {17},
number = {5},
pages = {361-368},
year = {1993},
issn = {0167-7152},
author = {Barry C. Arnold and Enrique Castillo and Jose María Sarabia},
}

@article{Hanagal1996,
author = {David D. Hanagal},
title = {A multivariate pareto distribution},
journal = {Communications in Statistics - Theory and Methods},
volume = {25},
number = {7},
pages = {1471--1488},
year = {1996},
publisher = {Taylor \& Francis},
}

@misc{rootzen2017,
      title={Multivariate generalized Pareto distributions: parametrizations, representations, and properties}, 
      author={Holger Rootzén and Johan Segers and Jennifer L. Wadsworth},
      year={2017},
      eprint={1705.07987},
      archivePrefix={arXiv},
      primaryClass={math.ST}, 
}

@book{amari2016information,
  title={Information geometry and its applications},
  author={Amari, Shun-ichi},
  volume={194},
  year={2016},
  publisher={Springer}
}

@incollection{eguchi2021pythagoras,
  title={Pythagoras theorem in information geometry and applications to generalized linear models},
  author={Eguchi, Shinto},
  booktitle={Handbook of Statistics},
  volume={45},
  pages={15--42},
  year={2021},
  publisher={Elsevier}
}

@inproceedings{
han2020projections,
title={From em-Projections to Variational Auto-Encoder},
author={Tian Han and Jun Zhang and Ying Nian Wu},
booktitle={NeurIPS 2020 Workshop: Deep Learning through Information Geometry},
year={2020}
}

@article{csiszar1984information,
  title={Information geometry and alternating minimization procedures},
  author={Csisz{\'a}r, Imre},
  journal={Statistics and Decisions, Dedewicz},
  volume={1},
  pages={205--237},
  year={1984},
  publisher={Munich, Oldenburg Verlag}
}

@article{Newman_2005,
   title={Power laws, Pareto distributions and Zipf’s law},
   volume={46},
   ISSN={1366-5812},
   number={5},
   journal={Contemporary Physics},
   publisher={Informa UK Limited},
   author={Newman, MEJ},
   year={2005},
   month=sep, pages={323–351} }

@inproceedings{kingma2013auto,
    title={Auto-encoding variational bayes},
    author={Kingma, Diederik P and Welling, Max},
    booktitle = {The Second International Conference on Learning Representations},
    year = {2013}
}

@article{joo2020dirichlet,
  title={Dirichlet variational autoencoder},
  author={Joo, Weonyoung and Lee, Wonsung and Park, Sungrae and Moon, Il-Chul},
  journal={Pattern Recognition},
  volume={107},
  pages={107--514},
  year={2020},
  publisher={Elsevier}
}

@inproceedings{
floto2023the,
title={{The Tilted variational autoencoder: improving out-of-distribution detection}},
author={Griffin Floto and Stefan Kremer and Mihai Nica},
booktitle={The Eleventh International Conference on Learning Representations},
year={2023}
}

@inproceedings{tonolini20aspikeandslab,
  title = 	 {Variational Sparse Coding},
  author =       {Tonolini, Francesco and Jensen, Bj{\o}rn Sand and Murray-Smith, Roderick},
  booktitle = 	 {Proceedings of The 35th Uncertainty in Artificial Intelligence Conference},
  pages = 	 {690--700},
  year = 	 {2020},
  editor = 	 {Adams, Ryan P. and Gogate, Vibhav},
  volume = 	 {115},
  series = 	 {Proceedings of Machine Learning Research},
  month = 	 {22--25 Jul},
  publisher =    {PMLR},
}

@inproceedings{takahashi2018student,
  title={{Student-t variational autoencoder for robust density estimation}},
  author={Takahashi, Hiroshi and Iwata, Tomoharu and Yamanaka, Yuki and Yamada, Masanori and Yagi, Satoshi},
  booktitle = {Proceedings of the 27th International Joint Conference on Artificial Intelligence},
    pages = {2696–2702},
    location = {Stockholm, Sweden},
  year={2018}
}

@article{li2016renyi,
  title={R{\'e}nyi divergence variational inference},
  author={Li, Yingzhen and Turner, Richard E},
  journal={Advances in Neural Information Processing Systems},
  volume={29},
  year={2016}
}

@article{AKRAMI2022107886,
title = {A robust variational autoencoder using beta divergence},
journal = {Knowledge-Based Systems},
volume = {238},
pages = {107886},
year = {2022},
issn = {0950-7051},
author = {Haleh Akrami and Anand A. Joshi and Jian Li and Sergül Aydöre and Richard M. Leahy},
}

@inproceedings{
deasy2021alphavaes,
title={$\alpha$-{VAE}s : {Optimising variational inference by learning data-dependent divergence skew}},
author={Jacob Deasy and Tom Andrew McIver and Nikola Simidjievski and Pietro Lio},
booktitle={ICML Workshop on Invertible Neural Networks, Normalizing Flows, and Explicit Likelihood Models},
year={2021}
}

@misc{lafon2023vaeapproachsamplemultivariate,
      title={A VAE Approach to Sample Multivariate Extremes}, 
      author={Nicolas Lafon and Philippe Naveau and Ronan Fablet},
      year={2023},
      eprint={2306.10987},
      archivePrefix={arXiv},
      primaryClass={stat.ML},
}

@InProceedings{huster21a,
  title = {Pareto GAN: Extending the Representational Power of GANs to Heavy-Tailed Distributions},
  author =       {Huster, Todd and Cohen, Jeremy and Lin, Zinan and Chan, Kevin and Kamhoua, Charles and Leslie, Nandi O. and Chiang, Cho-Yu Jason and Sekar, Vyas},
  booktitle = 	 {Proceedings of the 38th International Conference on Machine Learning},
  pages = 	 {4523--4532},
  year = 	 {2021},
  editor = 	 {Meila, Marina and Zhang, Tong},
  volume = 	 {139},
  series = 	 {Proceedings of Machine Learning Research},
  month = 	 {18--24 Jul},
  publisher =    {PMLR}
}

@article{Feder2020,
  title = {Nonlinear 3D cosmic web simulation with heavy-tailed generative adversarial networks},
  author = {Feder, Richard M. and Berger, Philippe and Stein, George},
  journal = {Phys. Rev. D},
  volume = {102},
  issue = {10},
  pages = {103504},
  numpages = {18},
  year = {2020},
  month = {Nov},
  publisher = {American Physical Society},
}

@misc{chen2024robust,
      title={Robust Generative Learning with Lipschitz-Regularized $\alpha$-Divergences Allows Minimal Assumptions on Target Distributions}, 
      author={Ziyu Chen and Hyemin Gu and Markos A. Katsoulakis and Luc Rey-Bellet and Wei Zhu},
      year={2024},
      eprint={2405.13962},
      archivePrefix={arXiv},
      primaryClass={stat.ML},
}

@inproceedings{
laszkiewicz2022marginal,
title={Marginal tail-adaptive normalizing flows},
author={Mike Laszkiewicz and Johannes Lederer and Asja Fischer},
year={2022},
booktitle = 	 {Proceedings of the 39th International Conference on Machine Learning},
volume = 	 {162},
publisher =    {PMLR}
}

@misc{hickling2024,
      title={Flexible Tails for Normalizing Flows}, 
      author={Tennessee Hickling and Dennis Prangle},
      year={2024},
      eprint={2406.16971},
      archivePrefix={arXiv},
      primaryClass={stat.ML},
}

@misc{pandey2024heavytaileddiffusionmodels,
      title={Heavy-Tailed Diffusion Models}, 
      author={Kushagra Pandey and Jaideep Pathak and Yilun Xu and Stephan Mandt and Michael Pritchard and Arash Vahdat and Morteza Mardani},
      year={2024},
      eprint={2410.14171},
      archivePrefix={arXiv},
      primaryClass={cs.LG},
}

@inproceedings{
higgins2017betavae,
title={beta-{VAE}: {learning basic visual concepts with a constrained variational framework}},
author={Irina Higgins and Loic Matthey and Arka Pal and Christopher Burgess and Xavier Glorot and Matthew Botvinick and Shakir Mohamed and Alexander Lerchner},
booktitle={The Fifth International Conference on Learning Representations},
year={2017}
}

@article{gretton2012kernel,
  title={A kernel two-sample test},
  author={Gretton, Arthur and Borgwardt, Karsten M and Rasch, Malte J and Sch{\"o}lkopf, Bernhard and Smola, Alexander},
  journal={The Journal of Machine Learning Research},
  volume={13},
  number={1},
  pages={723--773},
  year={2012},
  publisher={JMLR. org}
}

@article{deng2012mnist,
  title={The mnist database of handwritten digit images for machine learning research},
  author={Deng, Li},
  journal={IEEE Signal Processing Magazine},
  volume={29},
  number={6},
  pages={141--142},
  year={2012},
  publisher={IEEE}
}

@inproceedings{liu2015faceattributes,
  title = {Deep Learning Face Attributes in the Wild},
  author = {Liu, Ziwei and Luo, Ping and Wang, Xiaogang and Tang, Xiaoou},
  booktitle = {Proceedings of International Conference on Computer Vision (ICCV)},
  month = {December},
  year = {2015} 
}

@inproceedings{Netzer2011SVHN,
title	= {Reading Digits in Natural Images with Unsupervised Feature Learning},
author	= {Yuval Netzer and Tao Wang and Adam Coates and Alessandro Bissacco and Bo Wu and Andrew Y. Ng},
year	= {2011},
booktitle	= {NIPS Workshop on Deep Learning and Unsupervised Feature Learning 2011}}

@article{Brenden2015Omniglot,
author = {Lake, Brenden and Salakhutdinov, Ruslan and Tenenbaum, Joshua},
year = {2015},
month = {12},
pages = {1332-1338},
title = {Human-level concept learning through probabilistic program induction},
volume = {350},
journal = {Science},
}

@article{Pickands1975,
author = {Pickands, James III},
title = {{Statistical Inference Using Extreme Order Statistics}},
volume = {3},
journal = {The Annals of Statistics},
number = {1},
publisher = {Institute of Mathematical Statistics},
pages = {119 -- 131},
year = {1975},
}

@inproceedings{Vincent2008DAE,
author = {Vincent, Pascal and Larochelle, Hugo and Bengio, Y. and Manzagol, Pierre-Antoine},
year = {2008},
month = {01},
pages = {1096-1103},
title = {Extracting and composing robust features with denoising autoencoders},
booktitle = {Proceedings of the 25th International Conference on Machine Learning},
}

@misc{im2016denoisingcriterionvariationalautoencoding,
      title={Denoising Criterion for Variational Auto-Encoding Framework}, 
      author={Daniel Jiwoong Im and Sungjin Ahn and Roland Memisevic and Yoshua Bengio},
      year={2016},
      eprint={1511.06406},
      archivePrefix={arXiv},
      primaryClass={cs.LG}, 
}

@inproceedings{
merity2017pointer,
title={Pointer Sentinel Mixture Models},
author={Stephen Merity and Caiming Xiong and James Bradbury and Richard Socher},
booktitle={International Conference on Learning Representations},
year={2017},
}

@article{Lian2025Cauchydiff, title={Cauchy Diffusion: A Heavy-tailed Denoising Diffusion Probabilistic Model for Speech Synthesis}, volume={39}, number={23}, journal={Proceedings of the AAAI Conference on Artificial Intelligence}, author={Lian, Qi and Qi, Yu and Wang, Yueming}, year={2025}, month={Apr.}, pages={24549-24557} }

@misc{sablica2025SphericalCauchy,
      title={Hyperspherical Variational Autoencoders Using Efficient Spherical Cauchy Distribution}, 
      author={Lukas Sablica and Kurt Hornik},
      year={2025},
      eprint={2506.21278},
      archivePrefix={arXiv},
      primaryClass={stat.ML},
}

@article{Geadah2024LVAE,
  author={Geadah, Victor and Barello, Gabriel and Greenidge, Daniel and Charles, Adam S. and Pillow, Jonathan W.},
  journal={Neural Computation}, 
  title={Sparse-Coding Variational Autoencoders}, 
  year={2024},
  volume={36},
  number={12},
  pages={2571-2601},}

@misc{bouayed2025conditionalt3vae,
      title={Conditional-$t^3$VAE: Equitable Latent Space Allocation for Fair Generation}, 
      author={Aymene Mohammed Bouayed and Samuel Deslauriers-Gauthier and Adrian Iaccovelli and David Naccache},
      year={2025},
      eprint={2509.02154},
      archivePrefix={arXiv}
}

@inproceedings{Richardson2003epinion,
author="Richardson, Matthew
and Agrawal, Rakesh
and Domingos, Pedro",
editor="Fensel, Dieter
and Sycara, Katia
and Mylopoulos, John",
title="Trust Management for the Semantic Web",
booktitle="The Semantic Web - ISWC 2003",
year="2003",
publisher="Springer Berlin Heidelberg",
pages="351--368",
}

@article{Bonneel2014SWD,
author = {Bonneel, Nicolas and Rabin, Julien and Peyré, Gabriel and Pfister, Hanspeter},
year = {2014},
month = {04},
pages = {},
title = {Sliced and Radon Wasserstein Barycenters of Measures},
volume = {51},
journal = {Journal of Mathematical Imaging and Vision},
}

@inproceedings{fu-etal-2019-cyclical,
    title = "Cyclical Annealing Schedule: A Simple Approach to Mitigating {KL} Vanishing",
    author = "Fu, Hao  and
      Li, Chunyuan  and
      Liu, Xiaodong  and
      Gao, Jianfeng  and
      Celikyilmaz, Asli  and
      Carin, Lawrence",
    editor = "Burstein, Jill  and
      Doran, Christy  and
      Solorio, Thamar",
    booktitle = "Proceedings of the 2019 Conference of the North {A}merican Chapter of the Association for Computational Linguistics: Human Language Technologies, Volume 1 (Long and Short Papers)",
    month = jun,
    year = "2019",
    address = "Minneapolis, Minnesota",
    publisher = "Association for Computational Linguistics",
    pages = "240--250",
}

@misc{kingma2017adammethodstochasticoptimization,
      title={Adam: A Method for Stochastic Optimization}, 
      author={Diederik P. Kingma and Jimmy Ba},
      year={2017},
      eprint={1412.6980},
      archivePrefix={arXiv},
      primaryClass={cs.LG},
}

@misc{loshchilov2019decoupledweightdecayregularization,
      title={Decoupled Weight Decay Regularization}, 
      author={Ilya Loshchilov and Frank Hutter},
      year={2019},
      eprint={1711.05101},
      archivePrefix={arXiv},
      primaryClass={cs.LG},
}

@misc{abiri2020variationalautoencodersstudentstprior,
      title={Variational auto-encoders with Student's t-prior}, 
      author={Najmeh Abiri and Mattias Ohlsson},
      year={2020},
      eprint={2004.02581},
      archivePrefix={arXiv},
      primaryClass={cs.LG},
}

@article{Scheffe1947,
author = {Henry Scheffe},
title = {{A Useful Convergence Theorem for Probability Distributions}},
volume = {18},
journal = {The Annals of Mathematical Statistics},
number = {3},
publisher = {Institute of Mathematical Statistics},
pages = {434 -- 438},
year = {1947},
}

@book{fang2017symmetric,
  title={Symmetric Multivariate and Related Distributions},
  author={Fang, Kai-Tai and Kotz, Samuel and Ng, Kai-Wai},
  year={2017},
  publisher={Chapman and Hall/CRC},
  series={Classics in Applied Mathematics}
}

@article{zhao2018infovae, title={InfoVAE: Balancing Learning and Inference in Variational Autoencoders}, volume={33},
number={01}, 
journal={Proceedings of the AAAI Conference on Artificial Intelligence}, 
author={Zhao, Shengjia and Song, Jiaming and Ermon, Stefano}, 
year={2019}, 
month={Jul.}, 
pages={5885-5892} }

@inproceedings{hao2023coupledvariationalautoencoder,
      title={Coupled Variational Autoencoder}, 
      author={Xiaoran Hao and Patrick Shafto},
      year={2023},
    booktitle={Proceedings of the 40th International Conference on Machine Learning},
}

@article{balkema1974residual,
  title={Residual life time at great age},
  author={Balkema, August A. and de Haan, Laurens},
  journal={Annals of Probability},
  volume={2},
  number={5},
  pages={792--804},
  year={1974},
  publisher={Institute of Mathematical Statistics}
}

@ARTICLE{Zhang2023Longtail,
  author={Zhang, Yifan and Kang, Bingyi and Hooi, Bryan and Yan, Shuicheng and Feng, Jiashi},
  journal={IEEE Transactions on Pattern Analysis and Machine Intelligence}, 
  title={Deep Long-Tailed Learning: A Survey}, 
  year={2023},
  volume={45},
  number={9},
  pages={10795-10816},}

@article{Baraba_si_1999,
   title={Emergence of Scaling in Random Networks},
   volume={286},
   ISSN={1095-9203},
   number={5439},
   journal={Science},
   publisher={American Association for the Advancement of Science (AAAS)},
   author={Barab{\'a}si, Albert-L{\'a}szl{\'o} and Albert, R{\'e}ka},
   year={1999},
   month={oct}, 
pages={509–512} 
}

@techreport{krizhevsky2009learning,
  title={Learning multiple layers of features from tiny images},
  author={Krizhevsky, Alex},
  year={2009},
  institution={University of Toronto},
  type={Technical Report}
}
\bibliographystyle{iclr2026_conference}
\newpage
\appendix
\tableofcontents
\section{Some Properties of the Multivariate Symmetric Pareto Distributions}\label{appendixA}
In this section, we provide some properties of the multivariate symmetric Pareto distributions. 

\subsection{From Mardia's One-sided Pareto to the Symmetric Pareto via Reparameterization}\label{app:mardia-to-sympareto}
We start from Mardia's $n$-variate Pareto distribution of the first kind \citep{Mardia1962}, whose joint density is given by
\[
p_n(x_1,\dots,x_n \mid \sigma,\nu)
=\frac{\Gamma(\nu+n)}{\Gamma(\nu)}\;\frac{1}{\bar{\sigma}}\,
\Bigg(\sum_{i=1}^n \frac{x_i}{\sigma_i}-n+1\Bigg)^{-(\nu+n)},
\qquad x_i>\sigma_i>0,\ \nu>0,
\]
where $\bar{\sigma}=\prod_{i=1}^n \sigma_i$. This form has a lower-bounded support anchored at the vector $\sigma$.

To shift the support to the positive orthant with a unit offset, we reparameterize by $y_i=x_i-\sigma_i$. The density becomes
\[
p_n(y_1,\dots,y_n \mid \sigma,\nu)
=\frac{\Gamma(\nu+n)}{\Gamma(\nu)}\;\frac{1}{\bar{\sigma}}\,
\Bigg(1+\sum_{i=1}^n \frac{y_i}{\sigma_i}\Bigg)^{-(\nu+n)},
\qquad y_i>0.
\]
Next, to align this form with the $\gamma$-flat family in (\ref{gammaflat}), we rescale the coordinate-wise scales by $\sigma_i \mapsto \nu \sigma_i$. This yields the one-sided (positive-orthant) Pareto density
\[
\Pcal_n^{+}(y_1,\dots,y_n \mid \sigma,\nu)
=\frac{\Gamma(\nu+n)}{\nu^n\Gamma(\nu)}\;\frac{1}{\bar{\sigma}}\,
\Bigg(1+\frac{1}{\nu}\sum_{i=1}^n \frac{y_i}{\sigma_i}\Bigg)^{-(\nu+n)},
\qquad y_i>0.
\]

Finally, we obtain a \emph{symmetric} distribution on the whole space by extending the support from the positive orthant to $\mathbb{R}^n$. Concretely, replace $y_i$ by $|x_i-\mu_i|$ (introducing a location parameter $\mu$) and adjust the normalizing constant by a factor $2^{-n}$ since the support is extended to all $2^n$ orthants. This gives the multivariate symmetric Pareto (symPareto) density
\[
\Pcal_n(x \mid \mu,\sigma,\nu)
= \frac{C_{n,\nu,\nu}}{\bar{\sigma}}\,
\left(1+\frac{1}{\nu}\left\|\frac{x-\mu}{\sigma}\right\|_{1}\right)^{-(\nu+n)},
\]
which coincides with (\ref{eqn:sympar}). Here $C_{n,\nu_1,\nu_2}=\dfrac{\Gamma(\nu_1+n)}{(2\nu_2)^{n}\Gamma(\nu_1)}$ and the division $(x-\mu)/\sigma$ is understood element-wise. In this way, the construction proceeds seamlessly from Mardia's one-sided form, through a reparameterization and $\nu\sigma$-scaling that reveals the $\gamma$-flat structure, to the desired symmetric extension on $\mathbb{R}^n$.

\paragraph{Marginal distribution of the symPareto distribution} 
For the $n$-variate standard symPareto distribution, the marginal distribution of each component $X_i$ is itself a univariate symPareto distribution. Its density can be computed as

\begin{align*}
    p_1(x_1) 
    &= \int_{\mathbb{R}} \cdots \int_{\mathbb{R}} 
    C_{n,\nu,\nu} \left(1+\tfrac{1}{\nu}\|x\|_1 \right)^{-(\nu+n)} 
    \, dx_2 \cdots dx_n \\
    &= \frac{\Gamma(\nu+n)}{2\Gamma(\nu)\nu^n} \cdot 
       \frac{\nu^{\,n-1}}{(\nu+n-1)\cdots(\nu+1)} 
       \left(1+\tfrac{1}{\nu}|x_1|\right)^{-(\nu+1)} \\
    &= \frac{1}{2} \left(1+\frac{1}{\nu}|x_1|\right)^{-(\nu+1)}.
\end{align*}

Thus each marginal has the same symmetric Pareto form in one dimension.  
By restricting to the positive half-line ($x>0$) and writing $\nu=1/\xi$, this reduces to
\[
p(x) = (1+\xi x)^{-(1/\xi+1)}, \qquad x>0,
\]
which coincides with the generalized Pareto distribution \citep{Pickands1975}. This fact is directly connected to classical extreme-value theory. According to the Pickands–Balkema–De Haan theorem \citep{balkema1974residual,Pickands1975}, the GPD arises as the universal limit law for threshold exceedances of a broad class of distributions.
Therefore, the symPareto distribution inherits marginal tail behavior that is theoretically consistent with the limit structure predicted by extreme-value theory.

\subsection{Statistics of the SymPareto Distribution}
\paragraph{Mean and variance} Let $X \sim \mathcal P_1(0,1,\nu)$. The expectation exists for $\nu>1$, and by symmetry of the density we have $E[X]=0$. 
When $\nu>2$, the variance is finite and can be computed as
\begin{align*}
    &Var(X) = E[X^2]\\
    &= \int_{-\infty}^\infty \frac{x^2}{2} \left(1+\frac{1}{\nu} |x|\right)^{-(\nu+1)} dx\\ 
    &=\int_{-\infty}^{0} \frac{x^2}{2} \left(1-\frac{1}{\nu} x\right)^{-(\nu+1)} dx + \int_{0}^\infty  \frac{x^2}{2} \left(1+\frac{1}{\nu} x\right)^{-(\nu+1)} dx \\
    &= \frac{\nu^3}{2} \left( \int_{1}^{\infty} (1-y)^2 y^{-(\nu+1)} \ dy + \int_{1}^{\infty} (z-1)^2 z^{-(\nu+1)} \ dz \right) \quad\left(y = 1 - \frac1\nu x, \ z = 1 + \frac1\nu x\right)\\ 
    &= \nu^3\left(\frac{1}{\nu-2}- \frac{2}{\nu-1} + \frac{1}{\nu}\right) = \frac{2\nu^2}{(\nu-1)(\nu-2)}.
\end{align*}
For the multivariate case $X \sim \Pcal_n(0,\sigma,\nu)$, 
the covariance between distinct components also vanishes by spherical symmetry \citep{fang2017symmetric}, 
although this does not imply independence.
\paragraph{The first central/non-central absolute moment} 
Let $X \sim \mathcal P_1(0,1,\nu)$. For $\nu>1$, the first central absolute moment of $X$ is
\begin{align*}
     E[|X|] &= \int_{0}^\infty x \left(1+\frac{1}{\nu} x\right)^{-(\nu+1)} dx\\ &= \nu^2 \cdot  \int_{0}^\infty t \left(1+t\right)^{-(\nu+1)} dt = \frac{\nu}{\nu-1}.
\end{align*}
The first non-central absolute moment about $t \in \mathbb{R}$ is given by
\begin{equation}\label{eq:Pareto_noncentral_moment}
E[|X+t|] = |t| + \frac{\nu}{\nu-1}\left(1  +\frac{|t|}{\nu}\right)^{-\nu+1}.
\end{equation}
To compute this, we split the integral into two cases depending on the sign of $t$:

\begin{align*}
     E[|X+t|] &= \int_{-\infty}^\infty \frac{|x+t| }{2}\left(1+\frac{1}{\nu} |x|\right)^{-(\nu+1)} dx\\ &= \underbrace{\int_{-\infty}^{-t} -\frac{(x+t)}{2} \left(1+\frac{1}{\nu} |x|\right)^{-(\nu+1)} dx}_{I_1} + \underbrace{\int_{-t}^\infty \frac{x+t}{2}\left(1+\frac{1}{\nu} |x|\right)^{-(\nu+1)} dx}_{I_2}
\end{align*}
1) $t \geq 0$
\begin{align*}
        I_1 &= -\frac12 \int_{-\infty}^{-t} (x+t)\left(1 - \frac{1}{\nu}  x\right)^{-(\nu+1)} dx\\
    &= -\frac12 \int_{1+t/\nu}^{\infty} (\nu(1-y)+t)y^{-(\nu+1)} \ \nu dy\\
    &= -\frac{\nu+t}{2}\left(1 + \frac{t}{\nu}\right)^{-\nu} + \frac{\nu^2}{2(\nu-1)}\left(1 + \frac{t}{\nu}\right)^{-\nu+1}\\
    &= \frac{\nu}{2(\nu-1)}\left(1 + \frac{t}{\nu}\right)^{-\nu+1}.\\
\end{align*}
\begin{align*}
    I_2 &= \frac{1}{2}\int_{-t}^{0} (x+t)\left(1 - \frac{1}{\nu}  x\right)^{-(\nu+1)} dx + \frac{1}{2}\int_{0}^{\infty} (x+t)\left(1 + \frac{1}{\nu}  x\right)^{-(\nu+1)} dx\\
    &= \frac{1}{2}\int_{1}^{1+t/\nu} (\nu(1-y)+t)y^{-(\nu+1)} \ \nu dy +\frac{1}{2} \int_{1}^{\infty} (\nu(z-1)+t)z^{-(\nu+1)} \nu dz\\
    &= \frac{\nu+t}{2}\left\{1-\left(1 + \frac{t}{\nu}\right)^{-\nu} \right\} -\frac{\nu^2}{2(\nu-1)}\left\{1-\left(1 + \frac{t}{\nu}\right)^{-\nu+1} \right\}+ \frac{\nu^2}{2(\nu-1)} + \frac{t-\nu}{2}\\
    &= t + \frac{\nu}{2(\nu-1)}\left(1 + \frac{t}{\nu}\right)^{-\nu+1} 
    \\
    & \therefore E[|X+t|] = I_1 +I_2= t + \frac{\nu}{\nu-1}\left(1 + \frac{t}{\nu}\right)^{-\nu+1}, \ t \geq 0.
\end{align*}

2) $t < 0$
\begin{align*}
    I_1 &= -\frac{1}{2}\int_{-\infty}^{0} (x+t)\left(1 - \frac{1}{\nu}  x\right)^{-(\nu+1)} dx - \frac{1}{2}\int_{0}^{-t} (x+t)\left(1 + \frac{1}{\nu}  x\right)^{-(\nu+1)} dx\\
    &= -\frac{1}{2}\int_{1}^{\infty} (\nu(1-y)+t)y^{-(\nu+1)} \ \nu dy - \frac{1}{2} \int_{1}^{1-t/\nu} (\nu(z-1)+t)z^{-(\nu+1)} \nu dz\\
    &= -\frac{(\nu+t)}{2}+\frac{\nu^2}{2(\nu-1)} - \frac{t-\nu}{2}\left\{1-\left(1 - \frac{t}{\nu}\right)^{-\nu} \right\} -\frac{\nu^2}{2(\nu-1)}\left\{1-\left(1 - \frac{t}{\nu}\right)^{-\nu+1} \right\}\\
    &= -t + \frac{\nu}{2(\nu-1)}\left(1 - \frac{t}{\nu}\right)^{-\nu+1}\\
    I_2 &= \frac12 \int_{-t}^{\infty} (x+t)\left(1 + \frac{1}{\nu}  x\right)^{-(\nu+1)} dx\\
    &= \frac12 \int_{1-t/\nu}^{\infty} (\nu(z-1)+t)z^{-(\nu+1)} \ \nu dz\\
    &= \frac{t-\nu}{2}\left(1 - \frac{t}{\nu}\right)^{-\nu} + \frac{\nu^2}{2(\nu-1)}\left(1 - \frac{t}{\nu}\right)^{-\nu+1}\\
    &= \frac{\nu}{2(\nu-1)}\left(1 - \frac{t}{\nu}\right)^{-\nu+1}. \\
    &\therefore E[|X+t|] = I_1 +I_2= -t + \frac{\nu}{\nu-1}\left(1  -\frac{t}{\nu}\right)^{-\nu+1}, \
     t < 0.
\end{align*}
Combining both cases leads to the unified expression in (\ref{eq:Pareto_noncentral_moment}).

\subsection{Convergence in Distribution of the SymPareto}\label{sec:limiting_behavior}

We now investigate convergence in distribution of the symPareto with respect to the parameter $\nu$. Notice that according to Scheff\'e's theorem \citep{Scheffe1947}, it's enough to check the convergence of the probability density functions as assuming regular condition for the measure space.

\begin{theorem}[Convergence in distribution of the symPareto under $\nu$ goes infinity]\label{thm:Limiting_sympareto}
For $n \geq 1$, fix $\mu , x \in \real^n$, and $\sigma \in \real^n_+$. Then, the limiting distribution of $\Pcal_n(x \mid\mu,\sigma,\nu)$ is given by:
\begin{equation}
\Pcal_n(x \mid \mu,\sigma,\nu) \xrightarrow{d} L_n(x\mid \mu,\sigma),
\end{equation}
where $\Lcal_n(x\mid \mu,\sigma)$ has i.i.d. univariate Laplace $\Lcal_1(\mu_i,\sigma_i)$ components, which is then given by
$$
\Lcal_n(x\mid \mu,\sigma) = \frac{1}{2^n\bar{\sigma}}\exp\left(-\norm{\frac{x-\mu}{\sigma}}_1\right).
$$
\end{theorem}
\begin{proof}
We analyze the limit of the normalizing constant $C_{n,\nu,\nu}$ as $\nu \to \infty$. Using the Stirling's approximation, 
    $$
    \Gamma(x+1) \sim \sqrt{2\pi x}\left(\frac{x}{e}\right)^x, \quad x > 0,
    $$
    we obtain
    \begin{align}
    \lim_{\nu \rightarrow \infty}C_{n,\nu,\nu} \nonumber&=    \frac{1}{2^n}  \lim_{\nu \rightarrow \infty}  \frac{\Gamma(\nu+n)}{\nu^n\Gamma(\nu)}\\
    \nonumber&= \frac{1}{2^n}   \lim_{\nu \to \infty}\sqrt{\frac{\nu+n-1}{\nu-1}}\frac{\left(1+\frac{n}{\nu-1}\right)^{\nu-1}\left(\frac{\nu+n-1}{e}\right)^n}{\nu^n}\\
    \label{eq:limit_Const_pareto}&= \frac{1}{2^n}.
    \end{align}
    For the unnormalized part (kernel) of the density, we observe that 
    \begin{align*}
        \lim_{\nu \rightarrow \infty} \frac{1}{\bar{\sigma}}\left( 1 + \frac{1}{\nu} \norm{\frac{x-\mu}{\sigma}}_1\right)^{-(\nu+n)} &=  \frac{1}{\bar{\sigma}}\exp\left(-\norm{\frac{x-\mu}{\sigma}}_1\right)\\
     &= \prod_{i=1}^n \frac{1 }{\sigma_i}\exp\left(-\left|\frac{x_i-\mu_i}{\sigma_i}\right|\right),
    \end{align*}     
    which shows that the symPareto converges pointwise to the product of univariate Laplace.
\end{proof}

\subsection{Proof of \Cref{thm:gammapower_upperbound}}
\begin{proof}
 Consider two $n$-variate symPareto distributions $p = \Pcal_n(\mu_1, \sigma_1, \nu)$ and $q = \Pcal_n(\mu_2,\sigma_2, \nu)$. To analyze these distributions within a $\gamma$-flat manifold, we set $\gamma = -\frac{1}{\nu + n}$. We then compute the integration for $\gamma$-power entropy and $\gamma$-power cross-entropy terms as follows:  
\begin{align*}
    \int p(x)^{1+\gamma} dx& =  C_{n,\nu,\nu}^{1+\gamma}\bar{\sigma}_1^{-\gamma} \cdot\bar{\sigma}_1^{-1} \int 
 \left(1+\frac{1}{\nu}\norm{\frac{x-\mu_1}{\sigma_1}}_1\right)^{-(\nu -1 + n)}dx\\ &= \bar{\sigma}_1^{-\gamma}\frac{C_{n,\nu,\nu}^{1+\gamma}}{C_{n,\nu-1,\nu}}\\
 &= \bar{\sigma}_1^{-\gamma}C_{n,\nu,\nu}^{\gamma} \left(\frac{\nu+n-1}{\nu-1}\right). 
\\
 \int q(x)^{1+\gamma}dx&= \bar{\sigma}_2^{-\gamma}C_{n,\nu,\nu}^{\gamma} \left(\frac{\nu+n-1}{\nu-1}\right),
\end{align*}
since
\begin{equation}\label{eq:ratio_of_constant}
    \frac{C_{n,\nu,\nu}}{C_{n,\nu-1,\nu}} = \frac{\frac{\Gamma(\nu+n)}{\Gamma(\nu)(2\nu)^n}}{\frac{\Gamma(\nu+n-1)}{\Gamma(\nu-1)(2\nu)^n}} = \frac{\nu +n -1}{\nu - 1}.
\end{equation}
Also,
\begin{align*}
&\int p(x)q(x)^\gamma dx  = C_{n,\nu,\nu}^\gamma\bar{\sigma}_2^{-\gamma} \expect{x \sim p}{\left(1+\frac{1}{\nu}\norm{\frac{x-\mu_2}{\sigma_2}}_1\right)}\\
&=C_{n,\nu,\nu}^\gamma\bar{\sigma}_2^{-\gamma} \left( 1+ \frac{1}{\nu} \sum_{i=1}^n\expect{x \sim p}{\left|\frac{x_{i}-\mu_{2,i}}{\sigma_{2,i}}\right|}\right) \\
&=C_{n,\nu,\nu}^\gamma\bar{\sigma}_2^{-\gamma} \left( 1+ \frac{1}{\nu} \sum_{i=1}^n
\frac{\sigma_{1,i}}{\sigma_{2,i}}\expect{z \sim \Pcal(0,\mathbf{1}_n,\nu)}{\left|z +\frac{\mu_{\Delta,i}}{\sigma_{1,i}}\right|}\right), \quad (\mu_{\Delta,i}:= \mu_{1,i} - \mu_{2,i})\\
&=C_{n,\nu,\nu}^\gamma\bar{\sigma}_2^{-\gamma} \left( 1+ \frac{1}{\nu} \sum_{i=1}^n
\frac{|\mu_{\Delta,i}|}{\sigma_{2,i}} + \frac{\nu}{\nu-1}\frac{\sigma_{1,i}}{\sigma_{2,i}}\left(1  +\frac{1}{\nu}\frac{|\mu_{\Delta,i}|}{\sigma_{1,i}}\right)^{-\nu+1}\right) \quad (\because \text{\Cref{eq:Pareto_noncentral_moment}})\\
&=C_{n,\nu,\nu}^\gamma\bar{\sigma}_2^{-\gamma} \left( 1+ \frac{1}{\nu} \norm{\frac{\mu_{\Delta}}{\sigma_{2}}}_{1} + \frac{1}{\nu-1}\norm{\frac{\sigma_{1}}{\sigma_{2}}\left(1  +\frac{1}{\nu}\frac{|\mu_{\Delta}|}{\sigma_{1}}\right)^{-\nu+1}}_{1}\right)
   \end{align*}
Hence, the $\gamma$-power entropy and cross-entropy are: 
\begin{align*}
   \hgamma{p}
    & = 
    - \left(
        \int p(x)^{1+\gamma} 
    \right)^\frac{1}{1+\gamma}
    = -\bar{\sigma}_1^{-\frac{\gamma}{1+\gamma}}C_{n,\nu,\nu}^{\frac{\gamma}{1+\gamma}} \left(\frac{\nu+n-1}{\nu-1}\right)^{\frac{1}{1+\gamma}} ,\\[3mm]
    \cgamma{p}{q}
    & =
    - \left(
       \int p(x)q(x)^\gamma 
    \right) \left(
        \int q(x)^{1+\gamma} 
    \right)^{-\frac{\gamma}{1+\gamma}}
    \nonumber\\
    &= - C_{n,\nu-1,\nu}^{\frac{\gamma}{1+\gamma}}\bar{\sigma}_2^{-\frac{\gamma}{1+\gamma}} \left( 1+ \frac{1}{\nu} \norm{\frac{\mu_{\Delta}}{\sigma_{2}}}_{1} + \frac{1}{\nu-1}\norm{\frac{\sigma_{1}}{\sigma_{2}}\left(1  +\frac{1}{\nu}\frac{|\mu_{\Delta}|}{\sigma_{1}}\right)^{-\nu+1}}_{1}\right).
\end{align*}
Combining the two terms, the $\gamma$-power divergence between $p$ and $q$ yields a closed-form expression:
\begin{align}
   \nonumber& \dgamma{p}{q}
    =
    \frac{1}{\gamma} \cgamma{p}{q} - 
    \frac{1}{\gamma}\hgamma{p} \\
    \label{eq:gamma_power_closedfrom}& =
    C'  \left[ \bar{\sigma}_2^{-\frac{\gamma}{1+\gamma}} \left( 1+ \frac{1}{\nu} \norm{\frac{\mu_{\Delta}}{\sigma_{2}}}_{1} + \frac{1}{\nu-1}\norm{\frac{\sigma_{1}}{\sigma_{2}}\left(1  +\frac{1}{\nu}\frac{|\mu_{\Delta}|}{\sigma_{1}}\right)^{-\nu+1}}_{1}\right) -\bar{\sigma}_1^{-\frac{\gamma}{1+\gamma}}\left(\frac{\nu + n -1}{\nu -1}\right)\right],
\end{align}
where $C' := C'(n,\nu,\gamma)=(\nu+n)C_{n,\nu-1,\nu}^{\frac{\gamma}{1+\gamma}}$ and (\ref{eq:ratio_of_constant}) is used in the last equation. We then put $\mu_\Delta = 0$ and get the closed form of $\dgamma{p_0}{q_0}$ (\ref{eq:Paretodgamma_mu0}).

Next, let $p_0 =\Pcal_n(0, \sigma_1,\nu)$ and $q_0= \Pcal_n(0, \sigma_2, \nu)$. To obtain an upper bound of $\dgamma{p}{q}$ in terms of $\dgamma{p_0}{q_0}$, we apply the triangle inequality to 
$|x_i-\mu_{2,i}| \le |x_i-\mu_{1,i}|+|\mu_{1,i}-\mu_{2,i}|$. 
As a result, the cross-entropy term admits the following bound: 
\begin{align*}
    \int p(x)q(x)^\gamma 
&=C_{n,\nu,\nu}^\gamma\bar{\sigma}_2^{-\gamma} \left( 1+ \frac{1}{\nu} \sum_{i=1}^n\expect{x \sim p}{\left|\frac{x_{i}-\mu_{2,i}}{\sigma_{2,i}}\right|}\right) \\ 
&\leq C_{n,\nu,\nu}^\gamma\bar{\sigma}_2^{-\gamma} \left( 1+ \frac{1}{\nu} \sum_{i=1}^n\expect{x \sim p}{\frac{\sigma_{1,i}}{\sigma_{2,i}}\left|\frac{x_{i}-\mu_{1,i}}{\sigma_{1,i}}\right| + \left|\frac{\mu_{1,i}-\mu_{2,i}}{\sigma_{2,i}}\right|}\right) \\
& = C_{n,\nu,\nu}^\gamma\bar{\sigma}_2^{-\gamma} \left( 1+ \frac{1}{\nu} \sum_{i=1}^n\frac{\sigma_{1,i}}{\sigma_{2,i}}\left(\frac{\nu}{\nu-1}\right) + \expect{x \sim p}{\left|\frac{\mu_{1,i}-\mu_{2,i}}{\sigma_{2,i}}\right|}\right) \\
&= C_{n,\nu,\nu}^\gamma\bar{\sigma}_2^{-\gamma} \left( 1+ \frac{1}{\nu-1}\norm{\frac{\sigma_{1}}{\sigma_{2}}}_1 + \frac{1}{\nu}\norm{\frac{\mu_1 - \mu_2}{\sigma_{2}}}_1\right)
\end{align*}
Using this result, we have an upper bound:
\begin{align*}
    \dgamma{p}{q}
    &\leq 
    C'  \left[ \bar{\sigma}_2^{-\frac{\gamma}{1+\gamma}} \left( 1+ \frac{1}{\nu-1}\norm{\frac{\sigma_{1}}{\sigma_{2}}}_1 + \frac{1}{\nu}\norm{\frac{\mu_1 - \mu_2}{\sigma_{2}}}_1\right) -\bar{\sigma}_1^{-\frac{\gamma}{1+\gamma}}\left(\frac{\nu + n -1}{\nu -1}\right)\right],\\
    &\leq \dgamma{p_0}{q_0}  
    + \left(\frac{C_{n,\nu-1,\nu}}{\bar{\sigma}_2}\right)^{^{\frac{\gamma}{1+\gamma}}}\left(1 + \frac{n}{\nu}\right)\norm{\frac{\mu_1 - \mu_2}{\sigma_{2}}}_1
\end{align*}
and equality holds when $\mu_1 = \mu_2$.
\end{proof}
\section{Computation for ParetoVAE}\label{appendixB}
This section
presents details of  computation %
involved with
the ParetoVAE models. 
\Cref{appendixB:proof_repram} provides the proof of \Cref{prop:repara_Pareto}. 
The subsequent subsections describe the construction process for heavy-tailed VAE variants, 
including ParetoVAE with $t$-decoder, ParetoVAE with symPareto decoder, and $t^3$VAE with symPareto decoder.

\subsection{Proof of \Cref{prop:repara_Pareto}}\label{appendixB:proof_repram}
\begin{proof}
    Let $Z \in \mathbb{R}^n$ and $W \in \real$ be independent random variables such that:
$$
Z=(Z_1,\cdots, Z_n), \ \ Z_i \iid \Lcal_1(0,1), \quad W \sim \mathrm{Gamma}(\nu,1),
$$

and denote their probability density function as $f_Z(z)$ and $f_W(w)$:
$$f_W(w) = \frac{1}{\Gamma(\nu)} w^{\nu - 1} e^{-w}, \quad w > 0, \qquad
f_Z(z) = \frac{1}{2^n} \exp\left(-\norm{z}_1 \right), \quad z \in \mathbb{R}^n.$$

Let $S = \frac{Z}{W}$. Then the probability density function of $S$ is given by:
\begin{align*}
f_S(s) &= \int_0^\infty f_{S,W}(s,w)dw\\
& = \int_0^\infty f_{Z,W}(sw,w) \cdot w^n \ dw\\
&= \int_0^\infty  f_Z(sw)  f_W(w) \cdot w^n \, dw \quad (\because Z \perp W)\\
&= \int_0^\infty w^n \cdot \left( \frac{1}{2} \exp\left( -\norm{sw}_1 \right) \right) \cdot \left( \frac{1}{\Gamma(\nu)} w^{\nu - 1} \exp(-w) \right) dw\\
&= \frac{1}{2^n\Gamma(\nu)}\int_0^\infty w^{\nu+n-1} \cdot \exp(-w(\norm{s}_1+1))dw \\
&= \frac{\Gamma(\nu+n)}{2^n\Gamma(\nu)}(\norm{s}_1 + 1)^{-(\nu+n)}.\\
\end{align*}
Therefore, the probability density function of $T =\nu S$ is
$$f_T(t) = \frac{\Gamma(\nu+n)}{(2\nu)^n\Gamma(\nu)}\left(1+\frac{\norm{t}_1}{\nu}\right)^{-(\nu+n)} = \mathcal{P}_n(t \mid 0,\mathbf{1}_n,\nu).$$
\end{proof}

\paragraph{Sampling algorithm} From \Cref{prop:repara_Pareto}, we summarize the sampling algorithm for symPareto distribution from Laplace and Gamma distribution as \Cref{alg:Sampling}:
\begin{algorithm}[!ht]
   \caption{Sampling algorithm for the symmetric multivariate Pareto distribution}
   \label{alg:Sampling}
\begin{algorithmic}
   \REQUIRE {$N$: \# of samples, 
         $m$ : Latent dimension, 
         $\nu$ : Hyperparameter for the Pareto prior}
\ENSURE $m$-variate symPareto sample $z \in {\real^m}$
    \STATE {Sample $x_i \iid \mathrm{Laplace}(0,1)$, for $i = 1,\cdots, m$.}
    \STATE {Assign $x = (x_1, \dots, x_n).$}
    \STATE {Sample $w \sim \mathrm{Gamma}(\nu, 1)$.}
    \STATE {Assign $z = x \cdot (\nu/w)$.}
\end{algorithmic}
\end{algorithm}
\subsection{General Decoder Construction: Student's $t$ and SymPareto}\label{appendixB:decoder_construction}
Following \Cref{table:heavyVAE_variants}, we provide an explicit construction of the joint decoder distributions followed by heavy-tailed VAE variants. 
\begin{equation*}
   p_\theta(x,z) \propto
   \left[
        1  + \frac{1}{\nu} \left(
            \norm{z}_p^p +
            \frac{1}{\sigma^q}
            \norm{x - \mu_\theta(z)}_q^q
        \right)
    \right]^{-\left(\frac{\nu+m}{p} + \frac{n}{q}\right)}, 
    \qquad p,q \in \{1,2\}.
\end{equation*}

The prior can be generalized by
\begin{equation*}
    p(z) \propto
   \left(
        1  + \frac{1}{\nu} 
            \norm{z}_p^p
    \right)^{-\frac{\nu+m}{p}}, 
    \qquad p \in \{1,2\}.
\end{equation*}
which implies the symPareto prior ($p=1$) or $t$-prior ($p=2$).
From this prior, the conditional decoder distribution can be derived as follows:
\begin{align*}
    p_\theta(x \mid z) 
    &\propto 
    \frac{\left[
        1 +  \frac{1}{\nu} \bigl(
            \norm{z}_p^p +
            \frac{1}{\sigma^q}
            \norm{x - \mu_\theta(z)}_q^q
        \bigr)
    \right]^{-\left(\frac{\nu+m}{p} + \frac{n}{q}\right)}}
    {\left(1 +  \frac{1}{\nu}\norm{z}^p_p  \right)^{-\frac{\nu + m}{p}}} \\[0.5em]
    &\propto  
    \left[
        1 + \frac{1}{q/p(\nu+m)}\cdot
            \frac{q/p(\nu + m)}{\nu + \norm{z}_p^p}\,
            \frac{1}{\sigma^q}
            \norm{x - \mu_\theta(z)}_q^q
    \right]^{-\left(\frac{\nu+m}{p} + \frac{n}{q}\right)}.
\end{align*}

By simplifying the ratio of the joint and the prior kernels, we obtain the following four cases depending on the choice of $p_\theta(x \mid z)$:
\begin{equation*}
    p_\theta(x \mid z) \;\propto\;
    \begin{cases}
        \mathcal{P}_n\!\left(x \,\middle|\, 
            \mu_\theta(z),\;
            \frac{\nu + \norm{z}_1}{\nu + m}\,\sigma \mathbf{1}_n,\;
            \nu + m
        \right), & (p,q)=(1,1) \\[0.75em]
        t_n\!\left(x \,\middle|\, 
            \mu_\theta(z),\;
            \frac{\nu + \norm{z}_1}{2\nu + 2m}\,\sigma^2 I_n,\;
            2\nu + 2m
        \right), &( p,q)=(1,2)\\
        \Pcal_n\!\left(x \,\middle|\, 
            \mu_\theta(z),\;
            \frac{2(\nu + \norm{z}^2_2)}{\nu + m}\,\sigma \mathbf{1}_n,\;
            \frac{\nu+m}{2}
        \right), &( p,q)=(2,1)\\
        t_n\!\left(x \,\middle|\, 
            \mu_\theta(z),\;
            \frac{\nu + \norm{z}^2_2}{\nu + m}\,\sigma^2 I_n,\;
            \nu + m
        \right), &( p,q)=(2,2)\\
        
    \end{cases}
\end{equation*}
which implies symPareto decoder ($q=1$) and t-decoder ($q=2$). Note that the symPareto decoders employ element-wise scale parameters ($\sigma \mathbf{1}_n$), 
whereas $t$-decoders use covariance scaling ($\sigma^2 I_n$).

\subsection{Derivation of the $\gamma$-loss for  ParetoVAE with $t$-decoder}\label{appendix:loss_of_ppt}
\subsubsection{Derivation of the Raw $\gamma$-loss}
The ParetoVAE starts from the heavy-tailed joint decoder model:
\begin{equation*}
    p_{\theta}(x,z) \propto
   \left[
        1  + \frac{1}{\nu} \left( \norm{z}_1 +
            \frac{\norm{x - \mu_\theta(z)}^2_2}{\sigma^2}
        \right)
    \right]^{-(\nu+m+\frac{n}{2})}, \ \sigma \in \mathbb{R}^+, \nu >1.
\end{equation*}
We first compute the normalizing constant $C$ by separating the integration over $x$ and $z$:
\begin{align*}
\nonumber&\int_{\mathbb{R}^{m}} \int_{\mathbb{R}^{n}} p_{\theta}(x,z)\,dx dz\\
&=\int_{\mathbb{R}^{m}}\left(1 +\frac{1}{\nu}\norm{z}_1\right)^{-(\nu+m+\frac{n}{2})}\int_{\mathbb{R}^{n}} \left[
        1  + \frac{1}{2(\nu+m)}\frac{2(\nu+m)}{\nu+\norm{z}_1}
            \frac{1}{\sigma^2}
            \norm{x - \mu_\theta(z)}_2^2 
    \right]^{-\frac{2\nu+2m+n}{2}}dx dz \\
\nonumber&=T^{-1}_{n,2\nu+2m} \sigma^n \left(2 + \frac{2m}{\nu}\right)^{-\frac {n}{2}}\int_{\mathbb{R}^{m}} \left(1 +\frac{1}{\nu}\norm{z}_1\right)^{-(\nu+m)} dz \\
\nonumber&=T^{-1}_{n,2\nu+2m} \sigma^n  \left(2 + \frac{2m}{\nu}\right)^{-\frac {n}{2}} C^{-1}_{m,\nu,\nu}
\end{align*}
Thus, the normalizing constant $C$ is
$$
C =  C_{m,\nu,\nu} T_{n,2\nu+2m} \sigma^{-n}  \left(2 + \frac{2m}{\nu}\right)^{\frac {n}{2}}.
$$
Remark that $T_{n,2\nu+2m}$ is the normalizing constant of $t_n(0,I_n 2\nu+2m)$.
This decomposition naturally yields the prior and conditional decoder distributions:
\begin{align*}
    p(z) &=\mathcal{P}_m(z \mid 0, \mathbf{1}_m,\nu)\\
    p_{\theta}(x \mid z) &=t_n(x\mid \mu_\theta(z), \frac{\nu + \norm{z}_1}{2\nu+2m}\sigma^2 I_n, 2\nu+2m)
\end{align*}
We also define the encoder as a symPareto distribution with $\nu+n/2$  to align the tail order with the joint exponent $(\nu+m+n/2)$:
\begin{align*}
    q_\phi(z|x) &=\mathcal{P}_m(z \mid \mu_\phi(x), \sigma_\phi(x),\nu+n/2).
\end{align*}

Next, we compute the $\gamma$-power divergence between two joint distributions $q_{\phi}$ and $p_{\theta}$. Setting
$\gamma = -\frac{2}{2\nu + 2m + n}$, the $\gamma$-entropy and $\gamma$-cross entropy corresponding to the joint distributions $p_{\theta}$ and $q_{\phi}$ can be expressed as follows:
\begin{align*}
    &\iint p_\theta(x,z)^{1+\gamma} dxdz 
    =
    \eexpect{z \sim p_{Z}}{x \sim p_\theta(\cdot|z)}{p_\theta(x,z)^\gamma}
    \nonumber\\
    & =
    C^{\gamma}
    \eexpect{
        z \sim p_{Z}
    }{
        x \sim p_\theta(\cdot|z)
    }{
        1  + \frac{1}{\nu} \left(\norm{z}_1 + 
            \frac{1}{\sigma^2}
            \norm{x - \mu_\theta(z)}_2^2
        \right)
    }
    \nonumber\\
    & = 
    C^{\gamma}
    \expect{
        z \sim p_{Z}
    }{
        1 + 
        \frac{1}{\nu}\norm{z}_1 + 
        \frac{1}{\nu\sigma^2} 
        \text{Tr} \left(
            \frac{2\nu+2m}{2\nu+2m-2} \cdot
            \frac{\nu+  \norm{z}_1}{2\nu+2m}\sigma^2 I_n
        \right)
    }
    \nonumber\\
    & =C^{\gamma}
    \expect{
        z \sim p_{Z}
    }{
        \left(1+ \frac{n}{2\nu+2m-2}\right)
            \left(1+\frac{1}{\nu}\norm{z}_1\right)
    }\\
    &= C^\gamma \left(1+ \frac{n/2}{\nu+m-1}\right) \left(1 + \frac{m}{\nu-1}\right)\\
     &= C^\gamma \left(\frac{\nu + m + n/2 - 1}{\nu-1}\right), \quad \nu > 1
\end{align*}
and 
\begin{align*}
    &\iint q_\phi(x, z) 
    p_\theta(x, z)^\gamma dxdz
    =
    \mathbb{E}_{x \sim p_{\data}}
    \mathbb{E}_{z \sim q_\phi(\cdot|x)} \left[
        p_\theta(x,z)^\gamma
    \right]
    \nonumber\\
    & =   C^\gamma
    \eexpect{
        x \sim p_{\data}
    }{
        z \sim q_\phi(\cdot|x)
    }{
        1  + \frac{1}{\nu} \left(\norm{z}_1+
            \frac{1}{\sigma^2}
            \norm{x - \mu_\theta(z)}_2^2
        \right)
    }
    \\
    & = C^\gamma
    \mathbb{E}_{x \sim p_{\data}} \biggl[
        1 +  \frac{1}{\nu}\norm{{\mu_\phi(x)}}_1 + \frac{\nu+n/2}{\nu(\nu+n/2-1)}\norm{r_\phi(x)}_1 + \frac{1}{\nu\sigma^2} 
            \mathbb{E}_{z \sim q_\phi(\cdot|x)}
            \norm{x - \mu_\theta(z)}_2^2
    \biggr],
\end{align*}
where
\begin{equation*}
    r_\phi(x) =\sigma_\phi(x)\left( 1 +\frac{|\mu_\phi(x)|}{(\nu+n/2)\sigma_\phi(x)}\right)^{-(\nu+n/2-1)}.
\end{equation*}

Thus,  the $\gamma$-power entropy becomes
\begin{align}
    \nonumber&\hgamma{q_\phi}
    =
    - \left(
        \iint q_\phi(x, z)^{1+\gamma} dxdz 
    \right)^\frac{1}{1+\gamma}
    \nonumber\\
     \nonumber&= - \left(
        \int \left( \int q_{\phi}(z|x)^{1+\gamma}dz\right)p_{\data}(x)^{1+\gamma} dx 
    \right)^\frac{1}{1+\gamma}
    \nonumber\\
    \label{eq:PI_term}& =
    - \underbrace{
        C_{m,\nu+n/2, \nu+n/2}^\frac{\gamma}{1+\gamma}
        \left(
            \frac{\nu+m+n/2-1}{\nu+n/2 - 1}
        \right)^\frac{1}{1+\gamma} 
    }_{=:\,C_1}
    \underbrace{\left(
        \int \bar{\sigma}_\phi(x)^{-\gamma} p_{\data}(x)^{1+\gamma} dx
    \right)^\frac{1}{1+\gamma}}_{P.I.},
\end{align} 
and the $\gamma$-power cross-entropy is
\begin{align*}
    &\cgamma{q_\phi}{p_\theta}
    =
    -\left(
        \iint q_\phi(x, z) 
        p_\theta(x, z)^\gamma dxdz
    \right) \left(
        \iint p_\theta(x, z)^{1+\gamma} dxdz
    \right)^{-\frac{\gamma}{1+\gamma}}
    \nonumber\\
    &=
    -\underbrace{ C^{\frac{\gamma}{1+\gamma}} \left(\frac{\nu+m+n/2-1}{\nu-1}\right)^{-\frac{\gamma}{1+\gamma}}
    }_{=:\,C_2} \\
    &\times 
    \mathbb{E}_{x \sim p_{\data}} \biggl[
        1 +  \frac{1}{\nu}\norm{{\mu_\phi(x)}}_1 + \frac{\nu+n/2}{\nu(\nu+n/2-1)}\norm{r_{\phi}(x)}_1 + \frac{1}{\nu\sigma^2} 
            \mathbb{E}_{z \sim q_\phi(\cdot|x)}
            \norm{x - \mu_\theta(z)}^2
    \biggr].
\end{align*} 
To approximate the power-form integral $P.I.$ in (\ref{eq:PI_term}), we adopt the following proposition from $t^3$VAE~\citep{kim2024tvariational}, which provides a first-order approximation of integrals involving $p_{\text{data}}$ with an $O(\gamma^2)$ error rate.

\begin{proposition}\label[proposition]{prop:firstorder_approx}
Let $\sigma$ be any positive continuous function, $\gamma\in (-1,0)$, and suppose the values
$$H_{j,k}:=\mathcal{H}_{j,k}(p_{\data}):=\int p_{\data}(x)^{1+j\gamma} \deter{\log p_{\data}(x)}^k dx$$
are finite for each $j\in \{0,1\}$, $k\in \{1,2\}$. Then for any compact set $\Omega\subseteq \supp p_{\data}$,
\begin{equation*}
\begin{gathered}
\left( \int_\Omega \sigma(x)^{-\gamma} p_{\data} (x)^{1+\gamma} dx \right)^{\frac{1}{1+\gamma}} - \int_\Omega \sigma(x)^{-\frac{\gamma}{1+\gamma}} p_{\data} (x) dx \\= \gamma \int_\Omega p_{\data}(x)\log p_{\data}(x)dx + O(\gamma^2).
\end{gathered}
\end{equation*}
\end{proposition}
\begin{proof}
    See Proposition 5 in \cite{kim2024tvariational}.
\end{proof}
Using this result, the $\gamma$-entropy of the joint variational distribution $q_\phi(x,z)$ becomes:
\begin{align*}
    \hgamma{q_\phi}
    =
    - C_1
    \int \bar{\sigma}_\phi(x)^{-\frac{\gamma}{1+\gamma}}p_{\data}(x) dx + C_1 \mathcal{H}(p_\data) + O(\gamma^2),
\end{align*} 
where $\mathcal{H}(p_{\text{data}})$ denotes the differential entropy.

Therefore, the $\gamma$-power divergence $\dgamma{q_\phi}{p_\theta}$ is:
\begin{align*}
    &D_\gamma(q_\phi\ \Vert \ p_\theta) = \frac{1}{\gamma} C_\gamma(q_\phi, p_\theta) - 
    \frac{1}{\gamma} H_\gamma(q_\phi)\\
    &\propto \mathbb{E}_{x \sim p_{\data}} \biggl[C_2\left(
       \frac{1}{\nu}\norm{\mu_\phi(x)}_1 + \frac{\nu+n/2}{\nu(\nu+n/2-1)}\norm{r_\phi(x)}_1 + \frac{1}{\nu\sigma^2} 
            \mathbb{E}_{z \sim q_\phi(\cdot|x)}
            \norm{x - \mu_\theta(z)}_2^2\right)
    \biggr.\\& \biggl.\qquad \qquad\qquad- C_1
    \bar{\sigma}_\phi(x)^{-\frac{\gamma}{1+\gamma}} + C_1 \mathcal{H}(p_\data)\biggr]  +O(\gamma^2) .
\end{align*}

To make the result simpler, let us define $C_{\text{reg}}$ as the ratio of $C_1$ to $C_2$.  By discarding additive constants and the order $\gamma^2$ error, and applying an appropriate rescaling to the $\gamma$-power divergence, we
obtain the \textit{raw} $\gamma$-loss: 
\begin{align}
\nonumber \mathcal{L}^{\text{raw}}_\gamma(\theta, \phi) &=  \mathbb{E}_{x \sim p_{\data}} \biggl[\frac{1}{\sigma^2} 
            \mathbb{E}_{z \sim q_\phi(\cdot|x)}
            \norm{x - \mu_\theta(z)}_2^2 \\&\qquad\qquad +\underbrace{ \norm{\mu_\phi(x)}_1 + \frac{\nu+n/2}{(\nu+n/2-1)}\norm{r_\phi(x)}_1- \nu C_{\text{reg}}\bar{\sigma}_\phi(x)^{-\frac{\gamma}{1+\gamma}}}_{=:R_\phi  (\text{regularizer term)}}  \biggr].\label{eq:ppt_rawloss}
\end{align}
This loss can be decomposed into an $\ell_2^2$ reconstruction term and a regularization term $R_\phi$, although the latter is less interpretable.

\subsubsection{Alternative Representation of the $\gamma$-loss }\label{appendix:alterloss_of_ppt}
We now present an alternative form of the $\gamma$-loss, expressed as the sum of a reconstruction term and a $\gamma$-power divergence regularizer. Consider the $\gamma$-power divergence between two symPareto distributions
$p_{\text{alt}} = \mathcal{P}_m(0,k \mathbf{1}_m,  \nu+n/2)$ and $q_\phi  = \mathcal{P}_m(\mu_\phi(x), \sigma_\phi(x),\nu + n/2)$
with $\gamma  = -\frac{2}{2\nu+2m+n}$. Denote $\nu_n = \nu + n/2$. Under the mild condition $1 + (m+1)\gamma \neq 0$, the divergence can be written as:
\begin{align}
   \nonumber &\dgamma{q_\phi}{p_{\text{alt}}}
    =
    \frac{1}{\gamma} \cgamma{q}{p_{\text{alt}}} - 
    \frac{1}{\gamma} \hgamma{q_\phi}\\
    \label{eq:alter_regularizer}& =
   C''\left[ k^{-\frac{m\gamma}{1+\gamma}} \left( 1+ \frac{1}{\nu_n} \norm{\frac{\mu_{\phi}(x)}{k}}_{1} + \frac{1}{\nu_n-1}\norm{\frac{\sigma_{\phi}(x)}{k}\left(1  +\frac{1}{\nu_n}\frac{|\mu_{\phi}(x)|}{\sigma_{\phi}(x)}\right)^{-\nu_n+1}}_{1}\right) \right.\\
  \nonumber &\left. \qquad -\bar{\sigma}_\phi(x)^{-\frac{\gamma}{1+\gamma}}\left(\frac{\nu_n + m -1}{\nu_n -1}\right)\right]\\
   \nonumber & =
     C''k^{-\frac{m\gamma}{1+\gamma}-1}\frac{1}{\nu_n} \left[\norm{\mu_{\phi}(x)}_{1} + \frac{\nu_n}{\nu_n-1}\norm{\sigma_{\phi}(x)\left( 1 +\frac{1}{\nu_n}\frac{|\mu_{\phi}(x)|}{\sigma_{\phi}(x)}\right)^{-\nu_n+1}}_{1} \right.\\
   \nonumber  &\left. \qquad -\bar{\sigma}_\phi(x)^{-\frac{\gamma}{1+\gamma}}(\nu_n)\left(\frac{\nu_n + m -1}{\nu_n -1}\right) k^{\frac{m\gamma}{1+\gamma}+1}\right] +  \text{const},
\end{align} 
where $C'' = (\nu_n+m)C_{m,\nu_n-1,\nu_n}^{\frac{\gamma}{1+\gamma}}$.
To align $R_\phi$ with the above $\gamma$-power divergence, 
we determine $k$ such that
\begin{align*}
    \nu C_{\text{reg}} & = (\nu+n/2 )\left(\frac{\nu+n/2 + m -1}{\nu+n/2-1}\right) k^{\frac{m\gamma}{1+\gamma}+1}.
\end{align*}
Thus, the $\gamma$-loss can be rewritten as the sum of the $\ell_2$ reconstruction term and the $\gamma$-power divergence between encoder and alternative prior. Finally, multiplying by a factor of 2 ensures consistency with the Gaussian MSE scaling, yielding the alternative $\gamma$-loss:
\begin{equation}\label{eq:alter_gammaloss_ppt}
\mathcal{L}^{\text{alt}}_\gamma(\theta, \phi) =  \mathbb{E}_{x \sim p_{\data}} \biggl[  
            \frac{1}{2\sigma^2} 
            \mathbb{E}_{z \sim q_\phi(\cdot|x)}
            \norm{x - \mu_\theta(z)}_2^2 + \alpha D_{\gamma}(q_\phi\mid\mid  p_{\text{alt}})\biggr].
\end{equation}
The simplified forms of $k$ and $\alpha$ are given as follows, with derivations provided below.
\[
k = \frac{2}{2+n/\nu}\left(\sigma^{-n}\pi^{-n/2} C_{n/2,\nu-1,\nu}\right)^{1/(\nu+n/2-1)}, 
\qquad 
\alpha = -\frac{\gamma\nu}{2C_2} > 0.
\]

\paragraph{Derivation of $k$ and $\alpha$ (ParetoVAE with $t$ decoder)}
First, we rewrite the ratio
\begin{align*}
    \frac{C_{m,\nu+n/2, \nu+n/2}
 }{C} &= \frac{C_{m,\nu+n/2, \nu+n/2}}{C_{m,\nu,\nu} T_{n,2\nu+2m} \sigma^{-n}  \left(2 + \frac{2m}{\nu}\right)^{\frac {n}{2}}}\\
 &= \sigma^n (\pi \nu)^{\frac n2} \frac{\Gamma (\nu)}{\Gamma(\nu + \frac n2)} \left(\frac{\nu}{\nu+\frac n2}\right)^{m} \\
 &= \sigma^n \pi ^{\frac n2} C^{-1}_{n/2,\nu,\nu} \left(\frac{\nu}{\nu+\frac n2}\right)^{m}.
\end{align*}

Using this identity, $k^{\frac{m\gamma}{1+\gamma}+1}$ reduces to
\begin{align*}
     &\left(\frac{ \nu}{\nu+n/2}\right)\left(\frac{ \nu+n/2-1}{\nu+n/2 + m -1}\right) C_{\text{reg}} \\
     &= \left(\frac{\nu}{\nu+n/2}\right)\frac{C_{m,\nu+n/2, \nu+n/2}^\frac{\gamma}{1+\gamma}
 }{C^{\frac{\gamma}{1+\gamma}}}\left(\frac{\nu+n/2+m-1}{\nu+n/2-1}\right)^{\frac{\gamma}{1+\gamma}}        \left(\frac{\nu+m+n/2-1}{\nu-1}\right)^{\frac{\gamma}{1+\gamma}}\\
 &= \left(\frac{\nu}{\nu+n/2}\right)\left(\frac{\nu+n/2-1}{\nu-1}\right)^{\frac{\gamma}{1+\gamma}}\frac{C_{m,\nu+n/2, \nu+n/2}^\frac{\gamma}{1+\gamma}
 }{C^{\frac{\gamma}{1+\gamma}}}\\
 &= \left(\frac{\nu}{\nu+n/2}\right)^{1+\frac{m\gamma}{1+\gamma}} \left\{\left(\frac{\nu+n/2-1}{\nu-1}\right)\sigma^n \pi ^{\frac n2} C^{-1}_{n/2,\nu,\nu}\right\}^{\frac{\gamma}{(1+\gamma)}} \\
 &= \left(\frac{\nu}{\nu+n/2}\right)^{1+\frac{m\gamma}{1+\gamma}} \left\{\sigma^n \pi ^{\frac n2} C^{-1}_{n/2,\nu-1,\nu}\right\}^{\frac{\gamma}{(1+\gamma)}}.
\end{align*}

Since 
$$\frac{\gamma}{1+\gamma} = -\frac{2}{2\nu + 2m + n - 2},\quad  \frac{m\gamma}{1+\gamma}+1 = \frac{-2m}{2\nu + 2m + n - 2} + 1 = \frac{2\nu + n -2}{2\nu + 2m + n - 2},
$$

we simplify the constant $k$ as follows:

\begin{align*}
k& = \left[\left(\frac{\nu}{\nu + n/2}\right)\left(\frac{\nu + n/2-1}{\nu + n/2+m-1}\right) C_{\mathrm{reg}}\right]^{{\frac{1+\gamma}{1+(m+1)\gamma}} }\\
&= \frac{2}{2+\nu^{-1}n} \left( \sigma^{-n} \pi^{-\frac n2} C_{n/2,\nu-1,\nu}\right)^{\frac{1}{\nu+n/2-1}}
\end{align*}
Finally, we simplify the constant $\alpha$ by using the above result:
\begin{align*}
    \alpha &= \frac 12 C''^{-1}  k^{\frac{m\gamma}{1+\gamma}+1} (\nu+n/2) \\
    &= \frac 12 (\nu+n/2+m)^{-1}C_{m,\nu+n/2-1,\nu+n/2}^{-\frac{\gamma}{1+\gamma}} \frac{\nu(\nu + n/2 -1)}{\nu +n/2 +m - 1} \frac{C_1}{C_2}
    \\
    &= \frac{\nu}{2\nu + 2m + n}\frac{1}{C_2}\\
    &= - \frac{\gamma \nu}{2C_2}.
\end{align*}

\subsection{Proof of \Cref{prop:limit_of_consts}}
\begin{proof}
We begin by deriving the limits of the normalizing constants $C_{n,\nu,\nu}$ and $T_{n,\nu}$ as $\nu \to \infty$. (\ref{eq:limit_Const_pareto}) shows that $$\lim_{\nu \rightarrow \infty}C_{n,\nu,\nu} 
    = \frac{1}{2^n}$$ 
by using the Stirling's approximation.
Using the same approximation, we obtain
        \begin{align*}
    \lim_{\nu \rightarrow \infty}T_{n,\nu} &=    \pi^{-\frac n2}  \lim_{\nu \rightarrow \infty}  \frac{\Gamma(\frac{\nu+n}{2})}{\nu^{\frac{n}{2}}\Gamma(\frac{\nu}{2})}\\
    &= \pi^{-\frac n2} \lim_{\nu \to \infty}\sqrt{\frac{\nu+n-2}{\nu-2}}\frac{\left(1+\frac{n}{\nu-2}\right)^{\frac {\nu-2}{2}}\left(\frac{\nu+n-2}{2e}\right)^{\frac n2}}{\nu^{\frac n2 }}\\
    &= (2\pi)^{-\frac{n}{2}}.
    \end{align*}
Since $\frac{\gamma}{1+\gamma} \to 0$ as $\nu \to \infty$ and the base inside the exponent remains bounded away from zero and infinity, it follows that
\begin{align*}
    \lim_{\nu \to \infty }C_2
    = \lim_{\nu \to \infty }\left\{C_{m,\nu,\nu} T_{n,2\nu+2m} \sigma^{-n}  \left(2 + \frac{2m}{\nu}\right)^{\frac {n}{2}} \left(\frac{\nu-1}{\nu+m+n/2-1}\right)\right\}^{\frac{\gamma}{1+\gamma}} = 1
\end{align*}
and thus
\begin{align}\label{eq:limit_alpha_for_nu}
    \lim_{\nu \to \infty }\alpha
    &= \lim_{\nu \to \infty }\frac{2\nu}{2\nu+2m+n}\cdot \frac{1}{2C_2} = \frac 12.
\end{align}
Next, we derive the limit of $k$ and $\beta$, which follows directly from the expression.
\begin{align*}
    \lim_{\nu \to \infty } k &=  \lim_{\nu \to \infty }  \frac{2}{2+\nu^{-1}n} \left( \sigma^{-n} \pi^{-\frac n2} C_{n/2,\nu-1,\nu}\right)^{\frac{1}{\nu+n/2-1}}= 1.
\end{align*}
\begin{align*}
    \lim_{\nu \to \infty } \beta &= \lim_{\nu \to \infty } \left(1+\frac{n}{\nu}\right)C^{\frac{\gamma}{1+\gamma}}_{n,\nu-1,\nu} \bar{\sigma}_2^{-\frac{\gamma}{1+\gamma}}\\
    &= 1.
\end{align*}
Next, we compute the limit of $\dgamma{q_\phi}{p_{\text{alt}}}$ in (\ref{eq:limit_alpha_for_nu}). 
As $\nu \to \infty$, each term converges to:
\begin{align*}
&\lim_{\nu \to \infty}  C'' \left[k^{-\frac{m\gamma}{1+\gamma}}  - \bar{\sigma}_\phi(x)^{-\frac{m\gamma}{1+\gamma}}\left(\frac{\nu +n/2+ m -1}{\nu+n/2 -1}\right) \right] = m\log\bar{\sigma}_\phi(x) - m\\
&\lim_{\nu \to \infty}   \frac{C''}{\nu+\frac{n}{2}} \norm{\frac{\mu_\phi(x)}{k}}_{1}  = \norm{\mu_\phi(x)}_1 \\
&\lim_{\nu \to \infty}  \frac{C''}{\nu+n/2-1} \norm{\frac{\sigma_{\phi}(x)}{k}\left(1  +\frac{1}{\nu+n/2}\frac{|\mu_{\phi}(x)|}{\sigma_\phi(x)}\right)^{-(\nu+n/2)+1}}_{1} = \norm{\sigma_{\phi}(x)\exp\left(-\frac{|\mu_{\phi}(x)|}{\sigma_\phi(x)}\right)}_1 .
\end{align*}

Combining these limits, we obtain 
\begin{align*}
    \lim_{\nu \to \infty }\dgamma{q_\phi}{p_{\text{alt}}} 
    = \sum_{i=1}^m \Bigl[
        \sigma_{\phi,i}(x)\exp\!\left(-\frac{|\mu_{\phi,i}(x)|}{\sigma_{\phi,i}(x)}\right) 
        + |\mu_{\phi,i}(x)| - \log \sigma_{\phi,i}(x) - 1
    \Bigr].
\end{align*}

To verify that this limiting form coincides with the KL divergence between two product form of univariate Laplace, consider
$
q(z)=\prod_{i=1}^m q_i(z_i)$ and $
p(z)=\prod_{i=1}^m p_i(z_i),
$
where $q_i = L_1(z_i \mid \mu_{1,i}, b_{1,i})$ and $p_i = L_1(z_i \mid \mu_{2,i}, b_{2,i})$. 

The KL divergence between $p(z)$ and $q(z)$ can be factorized as
\begin{align*}
    \dkl{q}{p} 
    &= \sum_{i=1}^m \dkl{q_i}{p_i} \\
    &= \sum_{i=1}^m 
       \frac{b_{1,i}\exp\!\left(-\frac{|\mu_{1,i}-\mu_{2,i}|}{b_{1,i}}\right) 
       + |\mu_{1,i}-\mu_{2,i}|}{b_{2,i}}
       + \log\!\left(\frac{b_{2,i}}{b_{1,i}}\right) - 1.
\end{align*}
By setting $\mu_{1,i} = \mu_{\phi,i}(x)$, 
$\mu_{2,i} = 0$, and $b_{1,i} = \sigma_{\phi,i}(x)$, 
the distributions $p(z)$ and $q(z)$ correspond to the limiting forms of $q_\phi$ and $p_{\text{alt}}(z)$ in \Cref{thm:Limiting_sympareto}. 
We therefore conclude that $$\lim_{\nu \to \infty }\dgamma{q_\phi}{p_{\text{alt}}} = \dkl{q_{\phi,\infty}}{p_{\text{alt},\infty}}.$$
\end{proof}

\subsection{Derivation of the Heavy-tailed VAEs with SymPareto Decoder}\label{appendixB:derivation_sympareto_decoder}
\subsubsection{ParetoVAE with SymPareto Decoder}
To match the exponent in (\ref{eq:joint_decoder_pareto}), we set
$\gamma = -\frac{1}{\nu + m + n}$. Since the joint decoder follows a symPareto structure, its normalizing constant is
$C = C_{n+m,\nu,\nu}\,\sigma^{-n}$.
We then compute the $\gamma$-entropy and $\gamma$-cross entropy for the joint distributions $p_\theta$ and $q_\phi$.

The only difference from \Cref{appendix:loss_of_ppt} lies in the terms involving $p_\theta(x|z)$. 
Repeating the same steps as \Cref{appendix:loss_of_ppt}, we obtain
\begin{align*}
    &\iint p_\theta(x,z)^{1+\gamma} dxdz 
    =
    \eexpect{z \sim p_{Z}}{x \sim p_\theta(\cdot|z)}{p_\theta(x,z)^\gamma}
    \nonumber\\
    & =
     C^{\gamma}
    \eexpect{
        z \sim p_{Z}
    }{
        x \sim p_\theta(\cdot|z)
    }{
        1  + \frac{1}{\nu} \left(\norm{z}_1 + 
            \frac{1}{\sigma}
            \norm{x - \mu_\theta(z)}_1
        \right)
    }
    \nonumber\\
    & = 
     C^{\gamma}
    \expect{
        z \sim p_{Z}
    }{
        1 + 
        \frac{1}{\nu}\norm{z}_1 + 
        \frac{n}{\nu} 
            \frac{\nu+ m}{\nu+m-1} \cdot
             \frac{(\nu +\norm{z}_1)}{\nu +m} 
    }
    \nonumber\\
    & = C^{\gamma}
    \expect{
        z \sim p_{Z}
    }{
        \left(1+ \frac{n}{\nu+m-1}\right)
            \left(1+\frac{1}{\nu}\norm{z}_1\right)
    }\\
    &= C^{\gamma}  \left(1+ \frac{n}{\nu+m-1}\right) \left(1 + \frac{m}{\nu-1}\right)\\
    &= C^{\gamma} \left(\frac{\nu+n+m-1}{\nu-1}\right),
\end{align*}

\begin{align*}
    \iint q_\phi(x, z)^{1+\gamma} dxdz 
    &=
    \int \left(
        \int q_\phi(z|x)^{1+\gamma} dz
    \right) p_{\data}(z)^{1+\gamma} dx
    \nonumber\\
    & =
    C_{m,\nu + n,\nu + n}^{1+\gamma} C^{-1}_{m,\nu+n-1,\nu+n}
    \int |\sigma_{\phi}(x)|^{-\gamma}p_{\data}(x)^{1+\gamma} dx,
\end{align*} 
\begin{align*}
    &\iint q_\phi(x, z) 
    p_\theta(x, z)^\gamma dxdz
    =
    \mathbb{E}_{x \sim p_{\data}}
    \mathbb{E}_{z \sim q_\phi(\cdot|x)} \left[
        p_\theta(x,z)^\gamma
    \right]
    \nonumber\\
    & =  C^{\gamma}
    \eexpect{
        x \sim p_{\data}
    }{
        z \sim q_\phi(\cdot|x)
    }{
        1  + \frac{1}{\nu} \left(\norm{z}_1+
            \frac{1}{\sigma}
            \norm{x - \mu_\theta(z)}_1
        \right)
    }
    \\
    & = C^{\gamma}
    \mathbb{E}_{x \sim p_{\data}} \biggl[
        1 + \frac{1}{\nu}\norm{\mu_\phi(x)}_1 + \frac{\nu+n}{\nu(\nu+n-1)}\norm{\tilde{r}_\phi(x)}_1 + \frac{1}{\nu\sigma} 
            \mathbb{E}_{z \sim q_\phi(\cdot|x)}
            \norm{x - \mu_\theta(z)}_1
    \biggr],
\end{align*}
where \begin{equation*}
    \tilde{r}_\phi(x) :=\sigma_\phi(x)\left( 1 +\frac{|\mu_\phi(x)|}{(\nu+n)\sigma_\phi(x)}\right)^{-(\nu+n-1)}.
\end{equation*}
Hence, the $\gamma$-cross entropy is given by:
\begin{align*}
    &\cgamma{q_\phi}{p_\theta}
    =
    -\left(
        \iint q_\phi(x, z) 
        p_\theta(x, z)^\gamma dxdz
    \right) \left(
        \iint p_\theta(x, z)^{1+\gamma} dxdz
    \right)^{-\frac{\gamma}{1+\gamma}}
    \nonumber\\
    &=
    -\underbrace{C^{\frac{\gamma}{1+\gamma}}\left(\frac{\nu+n+m-1}{\nu-1}\right)^{-\frac{\gamma}{1+\gamma}}
    }_{=:\,C_2} \\
    &\times 
    \mathbb{E}_{x \sim p_{\data}} \biggl[
        1 + \frac{1}{\nu}\norm{\mu_\phi(x)}_1 + \frac{\nu+n}{\nu(\nu+n-1)}\norm{\tilde{r}_\phi(x)}_1 + \frac{1}{\nu\sigma} 
            \mathbb{E}_{z \sim q_\phi(\cdot|x)}
            \norm{x - \mu_\theta(z)}_1
    \biggr],
\end{align*} 
and the $\gamma$-power divergence $\dgamma{q_\phi}{p_\theta}$ becomes:
\begin{align*}
    &D_\gamma(q_\phi\ \Vert \ p_\theta) = \frac{1}{\gamma} C_\gamma(q_\phi, p_\theta) - 
    \frac{1}{\gamma} H_\gamma(q_\phi)\\
    &\propto \mathbb{E}_{x \sim p_{\data}} \biggl[C_2\left(  \frac{1}{\nu\sigma} \mathbb{E}_{z \sim q_\phi(\cdot|x)}
            \norm{x - \mu_\theta(z)}_1+
       \frac{1}{\nu}\norm{\mu_\phi(x)}_1 + \frac{\nu+n}{\nu(\nu+n-1)}\norm{\tilde{r}_\phi(x)}_1
           \right)
    \biggr.\\& \biggl.\qquad \qquad\qquad- C_1
    \bar{\sigma}_\phi(x)^{-\frac{\gamma}{1+\gamma}} + C_1 \mathcal{H}(p_\data)\biggr] + O(\gamma^2)
\end{align*}
where $C_1$ is as defined in (\ref{eq:PI_term}), and the error term $O(\gamma^2)$ follows from the application of \Cref{prop:firstorder_approx}.

Discarding additive constants and up to an irrelevant positive scaling factor (cf. \Cref{appendix:loss_of_ppt}) and use $C_{\text{reg}}:=C_1/C_2$ again, the \textit{raw} $\gamma$-loss can be written as
\begin{align}\label{eq:gammaloss_paretoVAE_Pareto_decoder}
\mathcal{L}_\gamma(\theta, \phi) &=  \mathbb{E}_{x \sim p_{\data}} \biggl[\frac{1}{\sigma} 
            \mathbb{E}_{z \sim q_\phi(\cdot|x)}
            \norm{x - \mu_\theta(z)}_1 \biggr. \\ & \qquad \qquad \qquad \biggl. + \underbrace{\norm{\mu_\phi(x)}_1 + \frac{\nu+n}{(\nu+n-1)}\norm{\tilde{r}_\phi(x)}_1- \nu C_{\text{reg}}\bar{\sigma}_\phi(x)^{-\frac{\gamma}{1+\gamma}}}_{=:R_\phi (\text{regularizer)}}  \biggr].
\end{align}

Compared with (\ref{eq:ppt_rawloss}), the only difference lies in the reconstruction term, changing square of $\ell_2$ norm to $\ell_1$ one.

We further represent alternative form, by solving the equation with respect to $k$:
\begin{align*}
    \nu C_{\text{reg}} & = (\nu+n) \left(\frac{\nu+n + m -1}{\nu+n -1}\right) k^{\frac{m\gamma}{1+\gamma}+1},
\end{align*}
Then, the alternative form of the $\gamma$-loss becomes
\begin{equation*}
\mathcal{L}^{\text{alt}}_\gamma(\theta, \phi) =  \mathbb{E}_{x \sim p_{\data}} \biggl[  
            \frac{1}{\sigma} 
            \mathbb{E}_{z \sim q_{\phi}(\cdot|x)}
            \norm{x - \mu_\theta(z)}_1 + \alpha D_{\gamma}(q_\phi\mid\mid  p_{\text{alt}})\biggr],
\end{equation*}
where $p_{\text{alt}} =  \mathcal{P}_m(0, k \mathbf{1}_m,\nu+n)$ and $k= \left(\frac{\nu}{\nu+n}\right)\left(C_{n,\nu-1,\nu}
   \sigma^{-n}\right)^{\frac{1}{\nu+n-1}}$, $\alpha = -\frac{\gamma\nu}{C_2}$.

\paragraph{Derivation of $k$ and $\alpha$ (ParetoVAE with symPareto decoder)}
We first simplify $C_{\text{reg}}$ to obtain expressions for $k$ and $\alpha$:
Since
\begin{align*}
    \frac{C_{m,\nu + n,\nu+n}}{C_{n+m,\nu,\nu }} &= \frac{\Gamma(\nu+n+m)}{2^m(\nu+n)^m \Gamma(\nu+n)}\frac{2^{m+n}\nu^{m+n} \Gamma(\nu)}{\Gamma(\nu+n+m)}\\
    &= \frac{2^n \nu^n \Gamma(\nu)}{\Gamma(\nu+n)} 
    \left(\frac{\nu}{\nu+n}\right)^m\\
    &= C_{n,\nu,\nu}^{-1} 
    \left(\frac{\nu}{\nu+n}\right)^m,
\end{align*}
it follows that
\begin{align*} 
   & C_{\text{reg}}:= \frac{C_1}{C_2} = \frac{\left(\frac{\nu+n+m-1}{\nu+n-1} \right)^{\frac{1}{1+\gamma}}C_{m,\nu + n,\nu+n}^{\frac{\gamma}{1+\gamma}}}{C^{\frac{\gamma}{1+\gamma}}  \left(\frac{\nu+n+m-1}{\nu-1}\right)^{-\frac{\gamma}{1+\gamma}}}\\
   &= \frac{\nu+n+m-1}{(\nu-1)^{\frac{\gamma}{1+\gamma}} (\nu+n-1)^{\frac{1}{1+\gamma}}}\left(\frac{C_{m,\nu + n,\nu+n}}{C_{n+m,\nu,\nu }\sigma^{-n}}\right)^{\frac{\gamma}{1+\gamma}}\\
   &= \frac{\nu+n+m-1}{(\nu-1)^{\frac{\gamma}{1+\gamma}} (\nu+n-1)^{\frac{1}{1+\gamma}}}C_{n,\nu,\nu}^{-\frac{\gamma}{1+\gamma}} 
    \left(\frac{\nu}{\nu+m}\right)^{\frac{m\gamma}{1+\gamma}}\sigma^{\frac{n\gamma}{1+\gamma}}.
\end{align*}
This yields that
\begin{align*}
    k &= \left(\frac{\nu}{\nu+n}\cdot\frac{\nu+n -1}{\nu+n +m -1} C_{\text{reg}}\right)^{\frac{1+\gamma}{1+(m+1)\gamma}}\\
    &= \left\{\left(\frac{\nu}{\nu+n}\right)^{\frac{m\gamma}{1+\gamma}+1}\left(\frac{\nu+n -1}{\nu -1}  \right)^{\frac{\gamma}{1+\gamma}}C_{n,\nu,\nu}^{-\frac{\gamma}{1+\gamma}} 
   \sigma^{\frac{n\gamma}{1+\gamma}}\right\}^{\frac{1+\gamma}{1+(m+1)\gamma}} \\
       &= \left(\frac{\nu}{\nu+n}\right)\left\{\left(\frac{\nu+n -1}{\nu -1}  \right)C_{n,\nu-1,\nu}^{-1} 
   \sigma^{n}\right\}^{\frac{\gamma}{1+(m+1)\gamma}} \\
       &= \left(\frac{\nu}{\nu+n}\right)\left(C_{n,\nu-1,\nu}
   \sigma^{-n}\right)^{\frac{1}{\nu+n-1}}.
    \end{align*}
Finally, $\alpha$ is given by
\begin{align*}
    \alpha &= \frac{\nu+n}{\nu+n+m }C_{m,\nu+n-1,\nu+n}^{-\frac{\gamma}{1+\gamma}}  k^{\frac{m\gamma}{1+\gamma}+1}\\
    &= \frac{\nu+n}{\nu+n+m }C_{m,\nu+n-1,\nu+n}^{-\frac{\gamma}{1+\gamma}}\cdot \frac{\nu}{\nu+n}\cdot\frac{\nu+n -1}{\nu+n +m -1}\frac{C_1}{C_2} \\
    &= \frac{\nu}{\nu+n+m }C_{m,\nu+n-1,\nu+n}^{-1} C_{m,\nu+n,\nu+n}\cdot \frac{\nu+n -1}{\nu+n +m -1}\frac{1}{C_2}\\
    &= - \frac{\gamma\nu }{C_2}.
\end{align*}

\subsubsection{$t^3$VAE with SymPareto Decoder}\label{appendixB:t3vae_symPareto_dec}
From \Cref{appendixB:decoder_construction}, the joint decoder distribution is 
\begin{equation*}
    p_\theta(x,z) \propto
   \left[
        1  + \frac{1}{\nu} \left(
            \norm{z}_2^2 +
            \frac{1}{\sigma}
            \norm{x - \mu_\theta(z)}_1
        \right)
    \right]^{-\left(\frac{\nu+m}{2} + n \right)}.
\end{equation*}
The corresponding prior and decoder are
\begin{equation*}
    p(z) = t_m(z \mid 0, I_m ,\nu), 
    \qquad p_\theta(x \mid z) =  \Pcal_n (x \mid
            \mu_\theta(z),\;
            \frac{2(\nu + \norm{z}^2_2)}{\nu + m}\,\sigma \mathbf{1}_n,\;
            \frac{\nu+m}{2}).
\end{equation*}
We also use the encoder distribution
\[
q_\phi(z\mid x) = t_m\!\left(z \,\middle|\, \mu_\phi(x), \sigma_\phi(x)^2 I_m, \nu+2n\right), \quad \sigma_\phi(x)\in\mathbb{R}_+^m,
\]
which differs slightly from \citet{kim2024tvariational} (diagonal covariance, no $(1+\nu^{-1}n)^{-1}$ scaling). This simplification is harmless, since $\sigma_\phi(x)$ is learnable and typically assumed diagonal in practice.

We first derive the normalizing constant of the joint decoder:$$
C =   T_{m,\nu} C_{n,\frac{\nu+m}{2},\frac{\nu+m}{2}}\sigma^{-n}  \left(\frac{\nu+m}{2\nu}\right)^{\frac {n}{2}}.
$$
Set
$\gamma = -\frac{2}{\nu + m + 2n}$ to match the exponent in the joint decoder distribution. We then derive the $\gamma$-entropy and $\gamma$-cross entropy for the joint distributions $p_\theta$ and $q_\phi$.
From \citet{kim2024tvariational}, the $\gamma$-entropy is
\begin{align*}\hgamma{q_\phi} = 
    - \underbrace{
        T_{m,\nu+2n}^\frac{\gamma}{1+\gamma}
        \left(
            \frac{\nu+m+2n-2}{\nu+2n - 2}
        \right)^\frac{1}{1+\gamma} 
    }_{=:\,C_1} \left(
        \int \bar{\sigma}_\phi(x)^{-\gamma} p_{\data}(x)^{1+\gamma} dx
    \right)^\frac{1}{1+\gamma}.
\end{align*}

For the joint distribution $p_\theta$, we compute
\begin{align*}
    &\iint p_\theta(x,z)^{1+\gamma} dxdz 
    =
    \eexpect{z \sim p_{Z}}{x \sim p_\theta(\cdot|z)}{p_\theta(x,z)^\gamma}
    \nonumber\\
    & =
     C^{\gamma}
    \eexpect{
        z \sim p_{Z}
    }{
        x \sim p_\theta(\cdot|z)
    }{
        1  + \frac{1}{\nu} \left(\norm{z}^2_2 + 
            \frac{1}{\sigma}
            \norm{x - \mu_\theta(z)}_1
        \right)
    }
    \nonumber\\
    & = 
     C^{\gamma}
    \expect{
        z \sim p_{Z}
    }{
        1 + 
        \frac{1}{\nu}\norm{z}^2_2 + 
        \frac{n}{\nu} 
            \frac{\nu+ m}{\nu+m-2} \cdot
             \frac{2(\nu +\norm{z}^2_2)}{\nu +m} 
    }
    \nonumber\\
    & = C^{\gamma}
    \expect{
        z \sim p_{Z}
    }{
        \left(1+ \frac{2n}{\nu+m-2}\right)
            \left(1+\frac{1}{\nu}\norm{z}^2_2\right)
    }\\
    &= C^{\gamma}  \left(1+ \frac{2n}{\nu+m-2}\right) \left(1 + \frac{m}{\nu-2}\right)\\
    &= C^{\gamma} \left(\frac{\nu+2n+m-2}{\nu-2}\right).
\end{align*}
\begin{align*}
    &\iint q_\phi(x, z) 
   p_\theta(x, z)^\gamma dxdz
    =
    \mathbb{E}_{x \sim p_{\data}}
    \mathbb{E}_{z \sim q_\phi(\cdot|x)} \left[
       p_\theta(x,z)^\gamma
    \right]
    \nonumber\\
    & =  C^{\gamma}
    \eexpect{
        x \sim p_{\data}
    }{
        z \sim q_\phi(\cdot|x)
    }{
        1  + \frac{1}{\nu} \left(\norm{z}^2_2+
            \frac{1}{\sigma}
            \norm{x - \mu_\theta(z)}_1
        \right)
    }
    \\
    & = C^{\gamma}
    \mathbb{E}_{x \sim p_{\data}} \biggl[
        1 + \frac{1}{\nu}\norm{\mu_\phi(x)}^2_2 + \frac{\nu+2n}{\nu(\nu+2n-2)}\norm{\sigma_\phi(x)}_1 + \frac{1}{\nu\sigma} 
            \mathbb{E}_{z \sim q_\phi(\cdot|x)}
            \norm{x - \mu_\theta(z)}_1
    \biggr].
\end{align*}
Thus,
\begin{align*}
    &\cgamma{q_\phi}{p_\theta}
    =
    -\left(
        \iint q_\phi(x, z) 
       p_\theta(x, z)^\gamma dxdz
    \right) \left(
        \iint p_\theta(x, z)^{1+\gamma} dxdz
    \right)^{-\frac{\gamma}{1+\gamma}}
    \nonumber\\
    &=
    -\underbrace{C^{\frac{\gamma}{1+\gamma}}\left(\frac{\nu+2n+m-2}{\nu-2}\right)^{-\frac{\gamma}{1+\gamma}}
    }_{=:\,C_2} \\
    &\times 
    \mathbb{E}_{x \sim p_{\data}} \biggl[
        1 + \frac{1}{\nu}\norm{\mu_\phi(x)}^2_2 + \frac{\nu+2n}{\nu(\nu+2n-2)}\norm{\sigma_\phi(x)}_1 + \frac{1}{\nu\sigma} 
            \mathbb{E}_{z \sim q_\phi(\cdot|x)}
            \norm{x - \mu_\theta(z)}_1
    \biggr].
\end{align*} 
and with \Cref{prop:firstorder_approx}, the $\gamma$-power divergence $\dgamma{q_\phi}{p_\theta}$ becomes:
\begin{align*}
    &D_\gamma(q_\phi\ \Vert \ p_\theta) = \frac{1}{\gamma} C_\gamma(q_\phi, p_\theta) - 
    \frac{1}{\gamma} H_\gamma(q_\phi)\\
    &\propto \mathbb{E}_{x \sim p_{\data}} \biggl[C_2\left(  \frac{1}{\nu\sigma} \mathbb{E}_{z \sim q_\phi(\cdot|x)}
            \norm{x - \mu_\theta(z)}_1+
       \frac{1}{\nu}\norm{\mu_\phi(x)}_2^2 + \frac{\nu+2n}{\nu(\nu+2n-2)}\norm{\sigma_\phi(x)}_1
           \right)
    \biggr.\\& \biggl.\qquad \qquad\qquad- C_1
    \bar{\sigma}_\phi(x)^{-\frac{\gamma}{1+\gamma}} + C_1 \mathcal{H}(p_\data)\biggr] + O(\gamma^2).
\end{align*}
Following the same steps as before, the raw $\gamma$-loss is
\begin{align*}
\mathcal{L}^{\text{raw}}_\gamma(\theta, \phi) &=  \mathbb{E}_{x \sim p_{\data}} \biggl[\frac{1}{\sigma} 
            \mathbb{E}_{z \sim q_\phi(\cdot|x)}
            \norm{x - \mu_\theta(z)}_1 \biggr. \\ & \qquad \qquad \qquad \biggl. + \underbrace{\norm{\mu_\phi(x)}_2^2 + \frac{\nu+2n}{(\nu+2n-2)}\norm{\sigma_\phi(x)}_1- \nu C_{\text{reg}}\bar{\sigma}_\phi(x)^{-\frac{\gamma}{1+\gamma}}}_{=:R_\phi (\text{regularizer)}}  \biggr].
\end{align*}

Compared with the previous alternative $\gamma$-loss of ParetoVAE models (\ref{eq:alter_gammaloss_ppt} and \ref{eq:gammaloss_paretoVAE_Pareto_decoder}) , it is notable that the $\ell_1$ regularization term of $\mu_\phi(x)$ is changed to the $\ell_2^2$ term and $\norm{r_\phi(x)}_1$ (or $\norm{\tilde{r}_\phi(x)}_1$) is simplified to $\norm{\sigma_\phi(x)}_1$.

We finally obtain an alternative representation of the raw $\gamma$-loss by solving the equation with respect to $k$:
\begin{align*}
    \nu C_{\text{reg}} & = (\nu+2n) \left(\frac{\nu+2n + m -2}{\nu+2n -2}\right) k^{\frac{m\gamma}{1+\gamma}+2},
\end{align*}
Accordingly, the $\gamma$-loss can be rewritten as
\begin{equation*}
\mathcal{L}^{\text{alt}}_\gamma(\theta, \phi) =  \mathbb{E}_{x \sim p_{\data}} \biggl[  
            \frac{1}{\sigma} 
            \mathbb{E}_{z \sim q_{\phi}(\cdot|x)}
            \norm{x - \mu_\theta(z)}_1 + \alpha D_{\gamma}(q_\phi\mid\mid  p_{\text{alt}})\biggr],
\end{equation*}
where $p_{\text{alt}} =  t_m(0, k^2 I_m,\nu+2n)$,   $\alpha = -\frac{\gamma\nu}{2C_2}$, and $$k=\left(\frac{\nu}{\nu+2n}\right)^{\frac12}\left[
(2\sigma^2)^{-\frac{n}{2}}C_{n,\frac{\nu}{2},\frac{\nu}{2}}
\left(\frac{\nu}{\nu+m}\right)^{\frac{n}{2}}
\right]^{\frac{2}{\nu+2n-1}}.$$

\paragraph{Derivation of $k$ and $\alpha$ ($t^3$VAE with Pareto decoder)}
We first compute $C_{\text{reg}}$ as:
\begin{align*} 
   & C_{\text{reg}}:= \frac{C_1}{C_2} = \frac{T_{m,\nu+2n}^\frac{\gamma}{1+\gamma}
        \left(
            \frac{\nu+m+2n-2}{\nu+2n - 2}
        \right)^\frac{1}{1+\gamma}}{   \left(T_{m,\nu} C_{n,\frac{\nu+m}{2},\frac{\nu+m}{2}}\sigma^{-n}  \left(\frac12+ \frac{m}{2\nu}\right)^{\frac {n}{2}}\frac{\nu-2}{\nu+2n+m-2}\right)^{\frac{\gamma}{1+\gamma}}}\\
        &= 
        \left(
            \frac{\nu+m+2n-2}{\nu+2n - 2}
        \right)\left( \nu^{-\frac n 2}T_{m,\nu+2n}^{-1}T_{m,\nu} C_{n,\frac{\nu+m}{2},\frac{\nu+m}{2}}\sigma^{-n}  \left(\frac{\nu + m}{2}\right)^{\frac {n}{2}}\right)^{-\frac{\gamma}{1+\gamma}}\\
        &=\left(
            \frac{\nu+m+2n-2}{\nu+2n - 2}
        \right)\left( C_{n,\frac{\nu}{2},\frac{\nu}{2}}\left(1 + \frac{2n}{\nu}\right)^{\frac m2} \left(\frac{\nu}{\nu+m}\right)^{\frac n2} (2\sigma^2)^{-\frac n2}\right)^{-\frac{\gamma}{1+\gamma}}
\end{align*}
This yields a simpler form of $k$ as 
\begin{align*}
    k &= \left(\frac{\nu}{\nu+2n}\cdot\frac{\nu+2n -2}{\nu+n +2m -2} C_{\text{reg}}\right)^{\frac{1+\gamma}{2+(m+1)\gamma}}\\
        &= \left(\frac{\nu}{\nu+2n}\right)^{\frac12}
\left[
(2\sigma^2)^{-\frac{n}{2}}C_{n,\frac{\nu}{2},\frac{\nu}{2}}
\left(\frac{\nu}{\nu+m}\right)^{\frac{n}{2}}
\right]^{\frac{2}{\nu+2n-1}}.
    \end{align*}
Finally, $\alpha$ is given by
\begin{align*}
\alpha &= \frac{\nu+2n}{C''} k^{\frac{m\gamma}{1+\gamma}+2}\\
&= -\gamma (\nu+2n)\left( \frac{\nu+2n-2}{\nu+2n+m-2}\right)^{-\frac{\gamma}{1+\gamma}} T_{m,\nu+2n}^{-\frac{\gamma}{1+\gamma}} \frac{\nu}{\nu+2n} \frac{\nu+2n-2}{\nu+2n+m-2} \frac{C_1}{C_2}\\
&= -\frac{\gamma\nu}{C_2}.
\end{align*}
\section{Experimental Details} \label{appendixC}
\paragraph{Common Environment}
All experiments are conducted using Python 3.12 and PyTorch 2.8 on a Linux Ubuntu 24.04 LTS system equipped with Intel\textsuperscript{\textregistered} Xeon\textsuperscript{\textregistered} Platinum 8568Y+ @ 2.3GHz (48 cores) processors and an NVIDIA RTX 6000 Ada GPU (48GB), with CUDA 13.0 and cuDNN 8.9.7. Additional details for each experimental setting are provided below.

\subsection{Details on Graph Degree Reconstruction}
The SNAP Epinions social network \citep{Richardson2003epinion} consists of 508,837 directed edges and 75,879 nodes. From this dataset, we compute the in-degree (the number of incoming edges) and out-degree (the number of outgoing edges) for each node. This results in a two-dimensional dataset with 75,879 $(\text{in-degree}, \text{out-degree})$ pairs, which exhibit a power-law distribution. 

The encoder and decoder are implemented as 2-layer MLPs with 256 units per layer. The latent dimension is set to 4, with a batch size of 512. We use the LeakyReLU activation function (negative slope 1e-4), followed by batch normalization. The model is trained with the Adam optimizer \citep{kingma2017adammethodstochasticoptimization}, using a learning rate of 0.0001. The dataset is randomly split into train/validation/test sets with proportions of (0.6, 0.2, 0.2).

\subsection{Details on Word Frequency Analysis}
We utilize the WikiText-2-raw dataset \citep{merity2017pointer}. All non-English characters are also filtered out. Although the full vocabulary contains 65,653 tokens, we choose to exclude words with a frequency of 4 or less. This is because these rare words, totaling 44,791, constitute approximately 70\% of the full vocabulary and serve as a significant impediment to stable model training. The remaining vocabulary of 20,862 tokens retains a sufficiently heavy-tailed distribution, which is characteristic of natural language.

For the analysis, the vocabulary is represented as 19,962-dimensional bag-of-words vectors. The head-and-tail split is defined as the 2,241 most frequent words (head) and the 2,241 least frequent words (tail), corresponding to words appearing exactly five times.  

The encoder and decoder are symmetrically structured, each consisting of a 3-layer MLP with 256 units per layer. The latent dimension is set to 64, and the batch size was 512. The ReLU activation function is used for all layers, and batch normalization is applied without the use of dropout. All models are trained using the AdamW optimizer \citep{loshchilov2019decoupledweightdecayregularization} with a fixed learning rate of 0.0005, without learning rate scheduling. The regularization weight was linearly scheduled.

\subsection{Details on Image Denoising Application}
Salt-and-pepper noise was applied to the datasets, with a noise probability defined as the likelihood of each pixel being corrupted. For corrupted pixels, a salt ratio of 0.5 was used, indicating an equal probability of a pixel being set to its maximum (salt) or minimum (pepper) intensity value.

The MNIST, SVHN, and CIFAR10 datasets are resized to $32\times32$ pixels, while the Omniglot and CelebA datasets are resized to 64×64 pixels. The latent dimensions are set to 16 for MNIST, 32 for SVHN, 64 for both CIFAR10 and Omniglot, and 128 for CelebA. A batch size of 512 is used for all datasets.

The encoder and decoder are constructed symmetrically in all experiments, with the number of stacked residual blocks being the architectural difference between datasets. Specifically, the networks for MNIST, SVHN, and CIFAR10 consist of 6 residual blocks, while the larger networks for Omniglot and CelebA utilized 8 residual blocks. 

The models were trained using the AdamW optimizer with a fixed learning rate of 0.0005. No learning rate scheduler is utilized. The regularization weight is selected from three schedules—constant, linear, and logistic—tuned specifically for each model and dataset. We observe that the logistic schedule is more effective for 1-channel images, while the linear schedule yields better results for 3-channel images.

The external classifiers are trained for each of the MNIST, SVHN, CIFAR10, and Omniglot. Their classification accuracies are 0.9976, 0.9611, 0.8452, and 0.8497, respectively. Specifically for Omniglot, the 1,623 character classes are re-categorized to 50 language classes.

\begin{table}[!t]
\centering
\caption{Relative runtime per training step (forward+backward+update) compared to the proposed $\gamma$-loss (normalized to $1.0$) on MNIST with batch size $128$.}
\label{tab:runtime_elbo_vs_gamma_trainstep}
\begin{tabular}{lcc}
\toprule
Method & Latent dim $m=32$ & Latent dim $m=64$ \\
\midrule
ParetoVAE ($\gamma$-loss) & 1.00 & 1.00 \\
ParetoVAE (ELBO, $K=1$)   & 1.02 & 1.04 \\
ParetoVAE (ELBO, $K=4$)   & 1.06 & 1.33 \\
ParetoVAE (ELBO, $K=16$)  & 1.24 & 1.40 \\
\bottomrule
\end{tabular}
\end{table}

\subsection{Comparison of Computational Cost versus ELBO}\label{appendixC:Computational_Cost}

This section quantifies the computational trade-off between ELBO-based training and our proposed $\gamma$-loss for learning the ParetoVAE.
We focus on the setting used in our experiments: a symPareto encoder/prior with a Student's $t$ decoder.
\paragraph{ELBO decomposition.}
For a datapoint $x$, the ELBO can be decomposed as
$$
\mathrm{ELBO}(x)
=
\mathbb{E}_{q_\phi(z|x)}[\log p_\theta(x|z)]
-\mathbb{E}_{q_\phi(z|x)}[\log q_\phi(z|x)]
+\mathbb{E}_{q_\phi(z|x)}[\log p(z)].
$$
With a $t$-decoder, the reconstruction term is of the form
$$
\mathbb{E}_{z \sim q_\phi(\cdot|x)}[\log p_\theta(x|z)]
\propto
\mathbb{E}_{z \sim q_\phi(\cdot|x)}
\left[
\log\left(
1+\frac{\|x-\mu_\theta(z)\|_2^2}{(\nu+m)\sigma^2}
\right)
\right].
$$
The entropy term $-\mathbb{E}_{q_\phi(z|x)}[\log q_\phi(z|x)]$ admits a closed form for our symPareto encoder; in our notation,
$$
\mathbb{E}_{q_\phi(z|x)}[\log q_\phi(z|x)]
=
-\frac{2(\nu+n+m)}{(\nu+n-1)^2}C_{n,\nu+n,\nu+n}
-\sum_{i=1}^m \log \sigma_{\phi,i}(x)
+\mathrm{const}.
$$
In contrast, the prior cross-entropy term $\mathbb{E}_{q_\phi(z|x)}[\log p(z)]$ has no closed-form expression under the symPareto prior.
Consequently, ELBO training requires a Monte Carlo approximation,
$$
\mathbb{E}_{q_\phi(z|x)}[\log p(z)]
\approx
\frac{1}{K}\sum_{j=1}^K \log p\bigl(z^{(j)}\bigr),
\qquad
z^{(j)} \sim q_\phi(\cdot|x),
$$
which (i) increases the wall-clock cost roughly linearly in $K$ and (ii) introduces additional estimator variance.
The latter effect is amplified when $q_\phi(z|x)$ is heavy-tailed.

\paragraph{Wall-clock time comparison}
We measured the wall-clock time per training step (forward + backward + optimizer update) on MNIST with batch size $128$,
and report relative runtime normalized so that the $\gamma$-loss runtime equals $1.0$. For reliable timing on GPU, we performed a warm-up phase and synchronized CUDA before and after timing.

Table~\ref{tab:runtime_elbo_vs_gamma_trainstep} summarizes results for latent dimensions $m \in \{32,64\}$ and Monte Carlo sizes $K \in \{1,4,16\}$. At $K=1$, the runtime difference is small.
However, the gap grows as either the Monte Carlo size $K$ or the latent dimension $m$ increases.
This is consistent with the fact that ELBO training must repeatedly evaluate $\log p(z^{(j)})$ for heavy-tailed samples, increasing both compute and estimator variance.
Overall, these measurements support the practical advantage of the $\gamma$-loss formulation when one seeks stable training without increasing Monte Carlo budget.

\subsection{Theoretical Justification of Denoising with ParetoVAE}\label{appendixC:denoise_theory}
In this section, we formalize the denoising task in \Cref{sec:denoising} and show that its $\gamma$-loss can be expressed as a sum of an $\ell_1$ reconstruction loss and a $\gamma$-power regularizer.

\textbf{Problem setup} We first describe the problem setting for the denoising task. This setting is analogous to the denoising criterion in \cite{im2016denoisingcriterionvariationalautoencoding}, 
which established an explicit loss formulation for Gaussian VAEs under denoising corruption

Let $x \sim p_\data$ denote data samples, and let $x' \sim r(x' | x)$ denote corrupted samples, where $r(x' | x)$ is the corruption distribution (e.g. $x' = x + \epsilon$ with $\epsilon \sim p_{\text{noise}}, \ x\perp \epsilon$). The corrupted input $x'$ is fed into the VAE, consisting of a conditional encoder $q_\phi(z | x')$ and decoder $p_\theta(x | z)$, yielding a reconstruction output $\hat{x}$. 

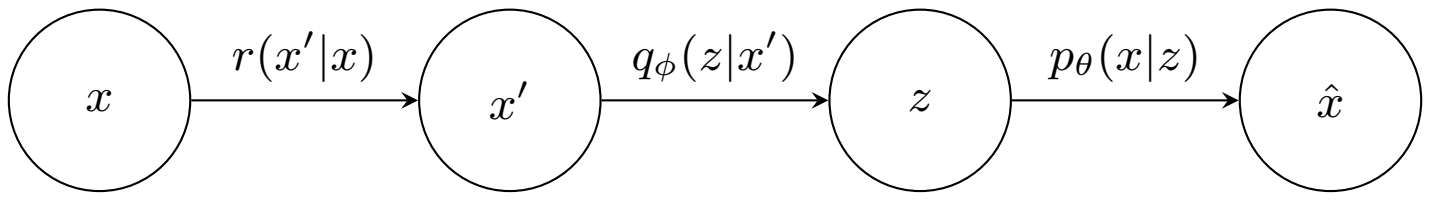
\begin{figure}[!t]
\centering
\begin{tikzpicture}[
    ->, 
    >=stealth, 
    node distance=1.5cm and 1.5cm,
    every node/.style={font=\small},
    latent/.style={draw, circle, minimum size=1.2cm}
    ]

    \node[latent] (x) {$x$};
    \node[latent, right=of x] (x2) {$x'$};
    \node[latent, right=of x2] (z) {$z$};
    \node[latent, right=of z] (xhat) {$\hat{x}$};

    \draw (x) -- 
    node[above] {$r(x'|x)$} (x2);
    \draw (x2) -- 
    node[above] {$q_\phi(z|x')$} (z);
    \draw (z) --
    node[above] {$p_\theta(x|z)$} (xhat);
\end{tikzpicture}
\caption{Graphical model of the denoising task}\label{fig:denoising_graphical_model}
\end{figure}

Our goal is to recover $x$ from $x'$, thereby achieving a denoising effect.
To formalize this setting, we impose a Markovian assumption under which the following conditional independencies hold, as depicted in \Cref{fig:denoising_graphical_model}:
\[
x \perp z \mid x', \quad x' \perp \hat{x} \mid z.
\]

Analogous to (\ref{eq:jointgammaproblem}), we consider two joint manifolds over $(x,z)$, where the effect of the corrupted input $x'$ is absorbed into $\tilde q_\phi(z\mid x)$:
\begin{align*}
    \mathcal{M}_{\text{model}} &= \{p_\theta(x, z) = p_\theta(x|z)\,p(z) : \theta \in \Theta\}, \\
    \mathcal{M}_{\text{data}} &= \{q_\phi(x, z) = p_{\text{data}}(x)\,\tilde{q}_\phi(z|x) : \phi \in \Phi\}, \quad \tilde{q}_\phi(z|x) = \int q_\phi(z|x') r(x'|x) dx'.
\end{align*}
We then formulate the joint minimization problem for the $\gamma$-loss, with the goal of deriving its explicit form:
\[
\argmin_{\phi \in \Phi, \theta \in \Theta} 
D_\gamma\!\left(q_\phi(x, z)\,\|\,p_\theta(x, z)\right).
\]

\paragraph{Derivation of the $\gamma$-loss for the denoising task}

First, the $\gamma$-power cross entropy is computed as follows:
\begin{align*}
    \cgamma{q_\phi(x, z)}{p_\theta(x, z)} &= -\int p_\data(x) \tilde{q}_\phi(z|x) \frac{p_\theta(x,z)^\gamma}{\norm{p_\theta(x,z)}^\gamma_{1+\gamma}} dz dx\\
    &=-\int p_\data(x) \left(\int q_\phi(z|x') r(x'|x) dx'\right)\frac{p_\theta(x,z)^\gamma}{\norm{p_\theta(x,z)}^\gamma_{1+\gamma}} dz dx\\
    &=-\int \int p_\data(x) q_\phi(z|x') \frac{p_\theta(x,z)^\gamma}{\norm{p_\theta(x,z)}^\gamma_{1+\gamma}}r(x'|x)  dz  dx'dx \\
    &= -\eexpect{x \sim p_\data}{x' \sim r(x'|x), z \sim  q_\phi (z|x')}{\frac{p_\theta(x,z)^\gamma}{\norm{p_\theta(x,z)}^\gamma_{1+\gamma}}}.
\end{align*}

For the $\gamma$-power entropy, define $\sigma_\phi(x)$ by
$
\hgamma{\tilde{q}_\phi(\cdot|x)} = -
\sigma_\phi(x)^{-\frac{\gamma}{1+\gamma}}.$ 
Applying Proposition~\ref{prop:firstorder_approx}, we obtain
\begin{align*}
\hgamma{q_\phi(x,z)}
&=
-
\left(
\int
p_{\data}(x)^{1+\gamma}
\left(
\int \tilde q_\phi(z| x)^{1+\gamma}\,dz
\right)
dx
\right)^{\frac{1}{1+\gamma}}\\
&= -
\int
p_{\data}(x)\,
\sigma_\phi(x)^{-\frac{\gamma}{1+\gamma}}
\,dx
+
\gamma \mathcal{H}(p_\data)
+
O(\gamma^2).
\end{align*}

Substituting $\hgamma{\tilde{q}_\phi(\cdot|x)}$ into the approximation yields
\begin{align*}
\hgamma{q_\phi(x,z)}
&=
\int
p_{\data}(x)\,
\hgamma{\tilde q_\phi(\cdot| x)}
\,dx
+
\gamma
\int
p_{\data}(x)\log p_{\data}(x)\,dx
+
O(\gamma^2)\\
&=
\mathbb E_{x\sim p_{\data}}
\big[
\hgamma{\tilde q_\phi(\cdot| x)}
\big]
+\gamma
\mathcal{H}(p_\data)
+
O(\gamma^2).
\end{align*}

Since $p_\theta(x,z)$ is a joint symPareto distribution and $\tilde q_\phi(z\mid x)$ remains in the conditional symPareto family after averaging over the corruption process, the resulting divergence has the similar form as in (\ref{eq:jointgammaproblem}):
\begin{equation*}
    \mathcal{L}_\gamma(\theta, \phi) =  \mathbb{E}_{x \sim p_{\data}} \mathbb{E}_{x' \sim r(\cdot|x)}\biggl[  
            \frac{1}{\sigma} 
            \mathbb{E}_{z \sim q_{{\phi}, \nu}(\cdot|x')}
            \norm{x - \mu_\theta(z)}_1 + 2\alpha D_{\gamma}(q_{\phi,0} \,\Vert\, p_{\text{alt}}) + 2\alpha\beta \norm{\mu_\phi(x)}_1 \biggr],
\end{equation*}
The only modification compared to the standard $\gamma$-loss (\ref{eq:gamma_loss_l1decoder}) is the additional expectation over the corrupted input $x' \sim r(\cdot | x)$.
\section{Discussion} \label{appendixD}

\paragraph{Computation cost for training} In contrast to models that involve numerical integration or iterative estimation of tail parameters, ParetoVAE leverages the closed-form expression of the $\gamma$-loss and the simple Laplace–Gamma mixture reparametrization of the symPareto distribution. This construction avoids computational bottlenecks and ensures stable training dynamics. Although the reparameterization involves one additional sampling step compared to light-tailed VAEs (e.g., Gaussian VAE or Laplace VAE), the runtime of ParetoVAE remains virtually identical to these models.

\paragraph{Tuning hyperparameter $\nu$}  
Recent VAE models based on Student's $t$ distributions \citep{kim2024tvariational, bouayed2025conditionalt3vae} highlight the challenge of tuning the hyperparameter $\nu$. ParetoVAE encounters a similar issue. Previous works have shown empirically that selecting $\nu$ from a suitable range (e.g., $\nu \in [2.5,20]$ in \citep{bouayed2025conditionalt3vae}) is sufficient for stable performance in high-dimensional settings, although this criterion lacks theoretical guarantees. \citet{abiri2020variationalautoencodersstudentstprior} propose learning $\nu$ in the latent space, but learning $\nu$ may require additional constraints or gradient estimators; in our preliminary attempts with additional structures to learn $\nu$, we did not observe consistent improvements.

To illustrate how performance depends on $\nu$, we vary the tail parameter $\nu$ over a wide range and report the resulting PSNR values in Table~\ref{tab:nu_sensitivity_psnr}.

To keep this appendix concise, we report PSNR only; SSIM and accuracy exhibit the same qualitative trend.
We also note that $t^3$VAE requires $\nu>2$, whereas ParetoVAE only requires $\nu>1$.

\begin{table}[!h]
\centering
\caption{PSNR sensitivity to the tail parameter $\nu$.}
\label{tab:nu_sensitivity_psnr}
\setlength{\tabcolsep}{4pt}
\begin{tabular}{lccccc}
\toprule
Model & $\nu=1.1$ & $\nu=2.1$ & $\nu=3.1$ & $\nu=5.1$ & $\nu=10.1$ \\
\midrule
ParetoVAE & 24.268 & 23.424 & 22.670 & 17.590  & 19.443 \\
$t^3$VAE  & --       & 17.812 & 17.878 & 19.403 & 19.044 \\
\bottomrule
\end{tabular}

\vspace{2pt}

\begin{tabular}{lccccc}
\toprule
Model & $\nu=15.1$ & $\nu=20.1$ & $\nu=25.1$ & $\nu=50.1$ & $\nu=100.1$ \\
\midrule
ParetoVAE & 17.590  & 12.064 & 11.991 & 12.041& 12.047 \\
$t^3$VAE  & 19.294 & 20.652 & 18.931 & 17.329 & 16.263 \\
\bottomrule
\end{tabular}

\end{table}

In our setup, ParetoVAE attains its best performance at moderate $\nu$ within a relatively narrow range compared to Student's $t$-based VAEs.
A plausible explanation is that symPareto already induces sufficiently heavy tails for relatively small $\nu$, so the robustness benefit saturates over a shorter interval.
Moreover, the $\ell_1$-based structure improves stability against sparse large deviations, further reducing the need to search over a wide range of $\nu$.
Nevertheless, there is still no theoretical foundation for optimal $\nu$ selection, and we regard this as an important open problem in the study of heavy-tailed generative models.

\paragraph{Training strategies for regularizer}
Balancing the individual terms of a combined loss function (reconstruction + regularizer) is a key challenge in training VAE-style models, as exemplified by methods such as \citep{higgins2017betavae} and \citep{fu-etal-2019-cyclical}. Similarly, it is important for ParetoVAE to achieve an appropriate balance between the reconstruction and regularization terms. To this end, we explored various scheduling methods and empirically found that adjusting the regularization weight with a logistic or linear function is more effective than using cyclic or cosine annealing. This effect is particularly evident when combining loss terms with disparate properties, such as an $\ell_1$-based reconstruction term with an $\ell^2_2$-based regularization term, or vice versa.

\end{document}